\documentclass[10pt,twocolumn,letterpaper]{article}
\usepackage[textwidth=6.875in,textheight=8.875in,top=1in,columnsep=0.3125in]{geometry}
\usepackage{times,xspace,graphicx,amsmath,amssymb,booktabs}
\usepackage[dvipsnames]{xcolor}
\usepackage[numbers,sort&compress]{natbib}
\usepackage[format=plain,labelformat=simple,labelsep=period,font=small,compatibility=false]{caption}
\usepackage[font=footnotesize,skip=3pt,subrefformat=parens]{subcaption}
\usepackage[shortlabels,inline]{enumitem}
\setlist[itemize]{noitemsep,leftmargin=*,topsep=0em}
\setlist[enumerate]{noitemsep,leftmargin=*,topsep=0em}
\usepackage[hyphens]{url}
\usepackage{stfloats}
\usepackage{array}
\usepackage{tabularx}
\usepackage{multirow}
\usepackage{algorithm}
\usepackage{algpseudocode}
\usepackage{placeins}
\newcommand{\method}{CoRRG\xspace}

\newcolumntype{Y}{>{\raggedright\arraybackslash}X}
\definecolor{linkblue}{rgb}{0.21,0.49,0.74}
\usepackage[breaklinks,colorlinks,allcolors=linkblue]{hyperref}
\usepackage[capitalize]{cleveref}
\crefname{section}{Sec.}{Secs.}
\Crefname{section}{Section}{Sections}
\crefname{table}{Tab.}{Tabs.}
\Crefname{table}{Table}{Tables}
\hypersetup{pdfauthor={Zehao Cao, Zelin Huang, Zhan Ma, Xun Cao, and Hao Chen}}
\makeatletter
\newcommand{\papersection}{\@startsection{section}{1}{\z@}%
  {-10pt plus -2pt minus -2pt}{7pt}{\large\bfseries}}
\newcommand{\papersubsection}{\@startsection{subsection}{2}{\z@}%
  {-8pt plus -2pt minus -2pt}{5pt}{\fontsize{11}{13}\selectfont\bfseries}}
\newcommand{\papersubsubsection}{\@startsection{subsubsection}{3}{\z@}%
  {-6pt plus -2pt minus -2pt}{3pt}{\normalsize\bfseries}}
\renewcommand{\section}{\@ifstar{\papersection*}{\papersectionnumbered}}
\newcommand{\papersectionnumbered}[1]{\papersection{\texorpdfstring{\hskip -1em.~}{}#1}}
\renewcommand{\subsection}{\@ifstar{\papersubsection*}{\papersubsectionnumbered}}
\newcommand{\papersubsectionnumbered}[1]{\papersubsection{\texorpdfstring{\hskip -1em.~}{}#1}}
\renewcommand{\subsubsection}{\@ifstar{\papersubsubsection*}{\papersubsubsectionnumbered}}
\newcommand{\papersubsubsectionnumbered}[1]{\papersubsubsection{\texorpdfstring{\hskip -1em.~}{}#1}}
\makeatother
\title{Generation Has Its Place: Coordinating Regional Refinement and Generation for Scalable Video Streaming}
\author{%
  Zehao Cao\textsuperscript{1}, Zelin Huang\textsuperscript{1},
  Zhan Ma\textsuperscript{1}, Xun Cao\textsuperscript{1},
  Hao Chen\textsuperscript{1}\thanks{Corresponding author.}\\[3pt]
  \normalsize\textsuperscript{1}Nanjing University\\
  \normalsize\texttt{caozehao@smail.nju.edu.cn}, \texttt{chenhao1210@nju.edu.cn}
}
\date{}
\begin{document}
\maketitle
\begin{abstract}
At low bitrates, distortion-oriented codecs often lose texture, while generative codecs improve perceptual quality but may alter source content and require substantial computation. Different regions within a frame have different reconstruction needs, motivating regional control to improve visual quality as well as preserving important video information. We present CoRRG (\textbf{Co}ordinating \textbf{R}egional \textbf{R}efinement and \textbf{G}eneration), a scalable video streaming framework that combines coded refinement and generation on a shared base stream. A cooperative sender–receiver design enables regional control without separately transmitting generation decisions. The method also reduces artifacts at regional boundaries and can adapt to different bandwidth and receiver resource limits. In our experiments, CoRRG reduces FVD by 52.0\% - 65.6\% on different datasets compared to the state-of-the-art method. The code is available at \url{https://github.com/ZhChessOvO/CoRRG}.
\end{abstract}
\suppressfloats[t]
\begin{figure}[t]
  \centering
  \includegraphics[width=\linewidth]{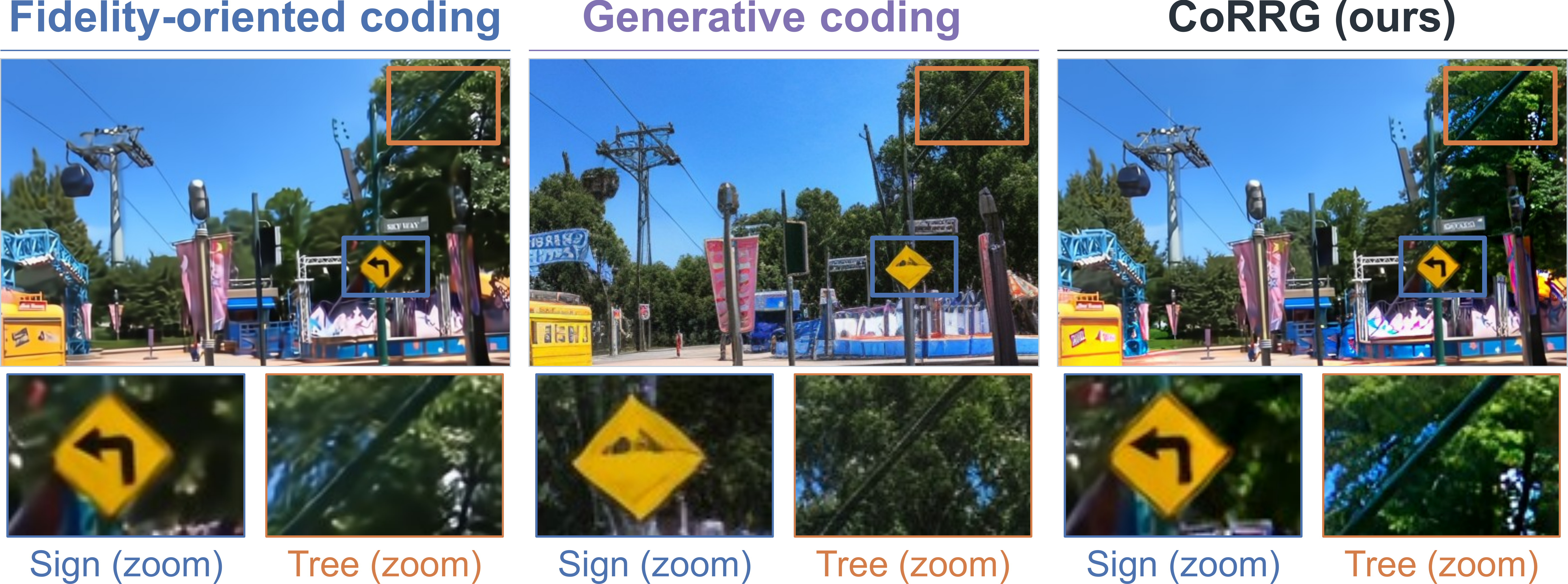}
  \caption{Regional control on a shared base stream. An important region retains the received codec reconstruction, while generation is confined to elsewhere.}
  \label{fig:motivation}
\end{figure}
\section{Introduction}
\label{sec:intro}

Video streaming needs to maintain useful visual quality over networks with limited bandwidth. The constraints force operation at low bitrates, leaving fewer bits to describe each frame. Although codecs exploit structure within and across frames to reduce transmitted data, a tight bitrate budget still limits the source information available at the receiver. Fine structure and texture become difficult to preserve, so reconstruction must make effective use of the limited transmitted information. Two approaches address this problem: distortion-oriented coding and generative coding.

Distortion-oriented neural codecs, such as the DCVC family~\cite{dcvcuf,dcvcrt2025,dcvcfm2024}, aim to reconstruct the source video as accurately as possible. They preserve source content and achieve high performance on pixel-level metrics such as PSNR. However, at low bitrates, quantization removes fine structure and texture, producing overly smooth reconstructions.

Generative codecs extend the coding pipeline with learned priors that synthesize plausible visual detail from compressed representations. Methods such as YODA and S$^2$VC~\cite{yoda,s2vc} use these priors to improve perceptual quality at low bitrates. However, the generated detail may differ from the source, leading to a trade-off between perceptual quality and source fidelity~\cite{rdp2019}. Generation also increases computation and memory requirements. In diffusion-based codecs, large generative models can require substantial computation and GPU memory, making them difficult to deploy on consumer devices.

Different regions within a frame have different reconstruction needs. For example, the text on a sign needs to be faithfully reconstructed, while grass may benefit more from natural-looking texture. Using the same approach across the whole frame can spend bits or computation on regions that benefit little, leaving fewer resources for regions where they would improve reconstruction more. \textbf{This mismatch motivates the need for regional control.} Regional control allows coded refinement and generation to be allocated according to the needs of each region. This allocation can also adapt to different bandwidth and computation limits.

Implementing this regional combination raises three challenges. First, how should the two operations be allocated across regions? Second, regional decisions need to be communicated between sender and receiver. A common way to represent these decisions is masks. But in video streaming, transmitting
masks adds bandwidth that cannot be ignored, especially at low bitrates. Third, independently reconstructed regions may differ in color and texture, causing visible seams at their boundaries. These artifacts need to be addressed when combining the regions.

We present CoRRG, a scalable video streaming framework that coordinates regional coded refinement and generation on a shared base stream. The sender uses source information to prioritize enhancement bundles, while the receiver selects regions for generation based on the received reconstruction. Joint training coordinates the decisions of the sender and receiver, while generation decisions are made locally at the receiver rather than transmitted separately. At inference, the sender ranks enhancement bundles and sends as many as the bandwidth allows, while the receiver selects regions for generation locally. Overlapping context and fixed multiband fusion reduce boundary artifacts without additional generator calls. The enhancement budget and receiver settings can be adjusted to match the available bandwidth and device resources.

Our main contributions are:
\begin{itemize}
  \item We present CoRRG. To the best of our knowledge, CoRRG is the first video streaming framework to jointly allocate incremental regional coded refinement and selective generation on a shared base stream. Its cooperative design coordinates sender-side enhancement selection with receiver-side generation selection without separately transmitting generation decisions.
  \item We adapt the generator to codec reconstructions with a phase-error penalty. We also combine overlapping regional outputs using fixed multiband fusion to reduce boundary artifacts without additional generator calls.
  \item Experiments demonstrate CoRRG's balance between source fidelity and perceptual quality. Compared with the state-of-the-art S$^2$VC, CoRRG better preserves important visual details.
\end{itemize}
\section{Related Works}
\label{sec:related}

\subsection{Video coding and scalable representations}
Learned video codecs exploit motion and temporal context~\cite{dvc2019}. Within the DCVC family, DCVC-FM supports variable-rate control~\cite{dcvcfm2024}, while DCVC-RT and DCVC-UF emphasize practical execution efficiency~\cite{dcvcrt2025,dcvcuf}. Layered video standards~\cite{svc2007,lcevc}, hierarchical video models~\cite{dhvc}, and progressive learned image coders~\cite{plonq,dpict} provide different forms of scalable reconstruction.

The DCVC codecs encode video at a chosen quality setting, but they are not designed for appending regional refinements. CoRRG adds regional enhancement bundles to a fixed base stream as bandwidth permits, while receiver-side regional generation can improve perceptual quality.

\subsection{Generative compression and restoration}
Adversarial image and video codecs synthesize detail from compact representations~\cite{hific2020,ganvc2022}, reflecting the distinction between source distortion and perceptual realism~\cite{rdp2019}. GVC1D uses compact one-dimensional latent tokens with short- and long-term temporal context~\cite{gvc1d}. Diffusion video codecs combine compressed representations with one-step generation~\cite{yoda,s2vc} or video-prior latent refinement~\cite{gnvcvd}. Compressed-content conditioning also guides diffusion image reconstruction~\cite{rdeic,sodec}. Prompt-based methods transmit learned prompts instead of conventional video bitstreams~\cite{promptus,scalablepromptus,promptmobile}. Their costly per-video prompt optimization limits them to video-on-demand (VoD) scenarios.

Generative methods can improve perceptual quality but may introduce unreliable details and incur high computation and GPU memory costs. CoRRG's regional strategy confines generation to selected areas, retaining its perceptual benefits while limiting important contents' changes, as well as reducing decoding time.

\subsection{ROI coding and spatial allocation}
Content-weighted image coding allocates bits according to local content~\cite{contentweighted}, while quality-map-controlled video coding adjusts reconstruction quality across regions~\cite{lrcdhvc}. These methods focus on where to spend coding bits. CoRRG decides where to use generation and coordinates it with regional coded refinement. Its cooperative design coordinates a source-aware sender with a receiver that makes generation decisions from the received reconstruction.
\section{Method}
\label{sec:method}

\begin{figure*}[t]
  \centering
  \includegraphics[width=\textwidth]{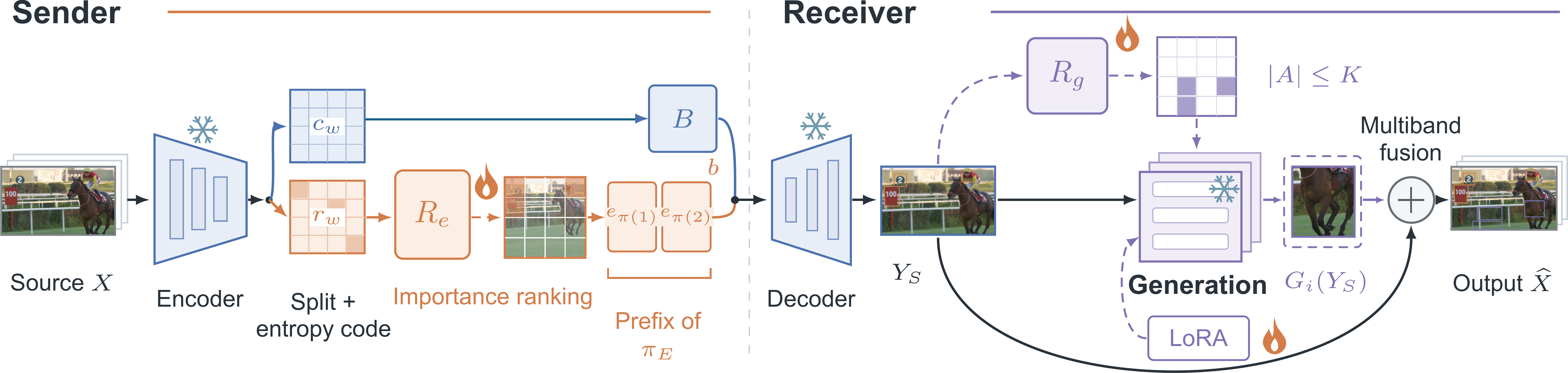}
  \caption{\method pipeline: sender-side refinement ranking and receiver-side regional generation. Snowflakes denote frozen pretrained weights, and flames denote training. All parameters are fixed at inference.}
  \label{fig:overview}
\end{figure*}

\subsection{Overview and problem formulation}
\label{sec:formulation}

We make regional decisions for a temporal window rather than for each frame. Let $X\in\mathbb{R}^{T\times H\times W\times 3}$ denote the source window, $B$ its base stream, and $E$ the set of regional enhancement bundles. The receiver decodes the base and received bundles $S\subseteq E$ to obtain $Y_S=\operatorname{Dec}(B,S)$. It then selects a set of spatial regions $A$ for generation. The final reconstruction is
\begin{equation}
  \widehat X=\mathcal F\bigl(Y_S,\{G_i(Y_S)\}_{i\in A},A\bigr),
  \label{eq:output}
\end{equation}
where $G_i$ generates region $i$ from $Y_S$ and its surrounding context. Each region is generated separately, and the fixed fusion rule $\mathcal F$ combines these outputs with $Y_S$.

The allocation aims to reduce reconstruction distortion under a transmission budget $b$ in bytes and a budget of $K$ selected generation regions:
\begin{equation}
 \min_{S,A} D(X,\widehat X)
 \quad\text{subject to}\quad
 R(B,S)\le b,\quad |A|\le K.
 \label{eq:objective}
\end{equation}
Here, $D$ measures distortion in the final fused output, and $R(B,S)$ counts all transmitted bytes, including required headers. Two learned decision models, called routers, approximate this allocation. The sender router $R_e$ ranks enhancement bundles spanning the window, while the receiver router $R_g$ selects generation regions for that window. Their learned parameters are denoted by $\theta_e$ and $\theta_g$. Both routers use lightweight convolutional encoders followed by MLP prediction heads. $R_e$ uses 3D convolutions to extract spatial and temporal features, while $R_g$ combines global and local visual features with the current region selection state.

\subsection{Inference pipeline}
\label{sec:refinement}
\label{sec:allocation}

As shown in \cref{fig:overview}, our pipeline assigns different actions to the sender and receiver, eliminating the need to transmit all regional decisions.

\paragraph{Base $B$ and regional enhancement $E$.}
The encoder first maps the source video to the quantized latent residuals of DCVC-UF~\cite{dcvcuf}. We split each integer symbol $n$ into a coarse index $c_w$ and a refinement offset $r_w$ using an odd interval width $w$:
\begin{equation}
 c_w=\left\lfloor\frac{n+\lfloor w/2\rfloor}{w}\right\rfloor,\qquad r_w=n-wc_w.
 \label{eq:split}
\end{equation}
The coarse indices form the base representation. The decoder uses the midpoint of each valid interval; the offset restores the original integer symbol. We entropy-code the coarse indices and the offsets conditioned on them, following the nested-quantization principle of scalable coding~\cite{plonq,dpict}. The base stream $B$ contains the initial I-frame, coarse P-frame symbols, and required metadata. We group the offsets into packets addressed by temporal chunk and latent region. The packets for one region across a routing window form an enhancement bundle $e_j$. \textbf{Entropy-coding and packet-format details are provided in the supplementary material.}

\paragraph{Sender-side importance ranking.}
The sender next decides which enhancement bundles should be sent first. Given the source video $X$ and enhancement bundles $E$, the sender router predicts scores for all bundles in a single forward pass:
\begin{equation}
 \{u_j^E\}_j=R_e(X,E;\theta_e).
 \label{eq:sender}
\end{equation}
The sender sorts the bundles directly by the predicted scores $u_j^E$ in descending order to form $\pi_E$. This ranking requires no video reconstruction or generator calls at the sender. The scores are computed once and remain fixed as bundles are transmitted.

\begin{figure*}[t]
  \centering
  \includegraphics[width=\textwidth]{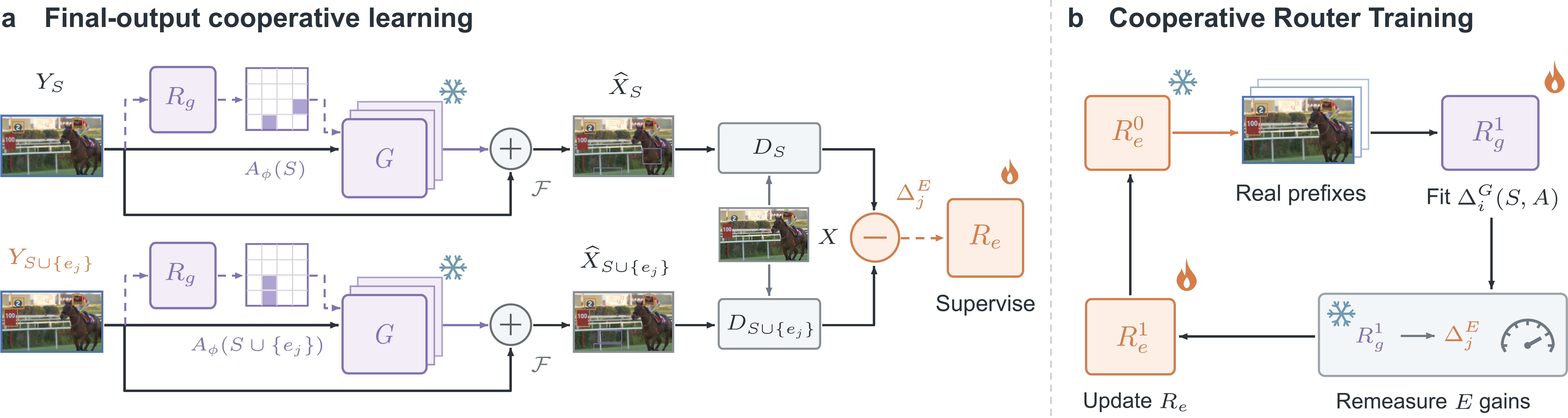}
  \caption{\method training. (a) Final-output gains define reference orderings for sender refinement ranking. (b) A receiver-then-sender adaptation cycle; superscripts $0$ and $1$ denote initial and adapted routers. Snowflakes and flames mark fixed and trainable components.}
  \label{fig:mechanisms}
\end{figure*}

\paragraph{Ordered transmission.}
For the resulting order $\pi_E=(e_{\pi(1)},\ldots,e_{\pi(M)})$, its first $m$ bundles form
\begin{equation}
 S_m=\{e_{\pi(1)},\ldots,e_{\pi(m)}\},\quad 0\le m\le M.
 \label{eq:prefix}
\end{equation}
The sender transmits the base stream followed by the longest complete prefix that fits the byte budget $b$. Counting the base stream and all required stream metadata together as $|B|$, the transmission cost is
\begin{equation}
 R(B,S)=|B|+\sum_{e_j\in S}|e_j|,
 \label{eq:bytes}
\end{equation}
where $|e_j|$ includes the bundle's payloads and packet headers. For a budget that can carry the base, the selected prefix length is
\begin{equation}
 m_b=\max\{m\in\{0,\ldots,M\}:R(B,S_m)\le b\}.
 \label{eq:prefix-budget}
\end{equation}
If the next bundle does not fit, transmission stops without splitting it. The same base and order therefore support different bandwidth budgets. 

\paragraph{Receiver-side generation selection.}
The receiver decodes the base and the received enhancement bundles to obtain $Y_S$. Let $Y_{\varnothing}=\operatorname{Dec}(B,\varnothing)$ denote the base reconstruction. Packet addresses identify the received enhancement coverage $P_E$.

The receiver then decides where generation can improve the reconstruction. It has no access to the source video or unsent enhancements. A lightweight encoder extracts visual features, and $R_g$ predicts the gain of adding each candidate region $i$ using
\begin{equation}
 \{u_i^G\}_i=R_g(Y_{\varnothing},Y_S,P_E,A;\theta_g),
 \label{eq:receiver}
\end{equation}
where $A$ contains the regions already selected for generation. Starting from $A=\varnothing$, the receiver adds the highest-gain unselected region, then updates the selected-set and neighbor features while reusing the visual features. Selection stops when no positive predicted gain remains or $|A|=K$. A region may receive enhancement, generation, both, or neither; received enhancements can change both the generation choices and their outputs.

\paragraph{Regional generation and fusion.}
\label{sec:fusion}
Each selected region is generated from the same reconstruction $Y_S$, together with a surrounding context margin (halo). To reduce generation time, we select keyframes at a configurable interval $\tau_G$. For each selected region, these keyframes are processed together as a lower-frame-rate video by the generator. Non-keyframes are obtained by linear interpolation between neighboring generated keyframes. Interpolation stays within each temporal window, with the same spatial allocation used across its frames.

The overlapping predictions are then combined with $Y_S$. Blending each region independently can weaken detail along shared edges because both regions fade toward the coded reconstruction. We instead average their generated residuals relative to $Y_S$, using weights that increase from the halo toward the core. Following multiresolution blending~\cite{multiband1983}, we separate this averaged residual $\delta$ into low- and high-frequency parts:
\begin{equation}
 L=\mathcal G_\sigma(\delta),\qquad H_\delta=\delta-L,
 \label{eq:bands}
\end{equation}
where $\mathcal G_\sigma$ smooths each frame and channel spatially. Starting from the feathered output $\widehat X_{\rm feather}$, the final reconstruction is
\begin{equation}
 \widehat X=(1-\Omega)\widehat X_{\rm feather}+\Omega\bigl(Y_S+\alpha_L L+\alpha_H H_\delta\bigr).
 \label{eq:fusion}
\end{equation}
Here, $\Omega$ marks each core's inner boundary band. The weights $\alpha_L$ and $\alpha_H$ follow distance to the outer boundary of the selected-core union, with a shorter transition for high-frequency detail. Fusion requires no additional generator calls or learned parameters, and unselected RGB pixels remain $Y_S$. \textbf{The fusion weights and boundary rules are provided in the supplementary material.}

\subsection{Router supervision and cooperative training}
\label{sec:cooperation}

This section shows how we make training labels, and our training strategy. Experiments show that the training can make the routers learn to protect regions with important information as well as improve overall visual quality, although the labels are not manually marked. \textbf{The supplementary material details the distortion function $D$, the LPIPS, PSNR, and temporal regression weights.}

\paragraph{Sender supervision.}
For received bundles $S$, the receiver selects regions, generates them, and fuses the results:
\begin{equation}
 \begin{split}
 A&=A_\phi(S;K),\\
 \mathcal T_\phi(S;K)&=\mathcal F\!\left(Y_S,\{G_i(Y_S)\}_{i\in A},A\right)
 \end{split}
 \label{eq:receiver-process}
\end{equation}
Here, $A_\phi$ denotes the selection by $R_g$, and $\phi$ fixes the receiver weights, generation assets, fusion settings, and random seeds. Under a fixed reference budget $K_{\rm ref}$, adding bundle $e_j\notin S$ gives
\begin{equation}
 \begin{split}
 \Delta_j^E(S;K_{\rm ref})={}&D\bigl(X,\mathcal T_\phi(S;K_{\rm ref})\bigr)\\
 &-D\bigl(X,\mathcal T_\phi(S\cup\{e_j\};K_{\rm ref})\bigr).
 \end{split}
 \label{eq:sender-target}
\end{equation}
We measure these gains as $S$ grows to construct a reference bundle ordering (\cref{fig:mechanisms}a). This ordering supervises $R_e$.

\paragraph{Receiver supervision.}
With $S$ fixed, we compare the fused outputs before and after adding region $i$ to the selected set $A$:
\begin{equation}
 \Delta_i^G(S,A)=
 D(X,\widehat X_{S,A})-
 D(X,\widehat X_{S,A\cup\{i\}}).
 \label{eq:receiver-target}
\end{equation}
Here, $\widehat X_{S,A}$ is the fused output for $S$ and $A$. Positive gains indicate useful generation choices. These labels depend on the current state $(S,A)$ and supervise the selection by $R_g$.

\paragraph{Training objectives.}
The router training objectives are
\begin{equation}
 \mathcal L_e=\mathcal L_{\rm order},\qquad
 \mathcal L_g=\mathcal L_{\rm reg}+\lambda_{\rm order}\mathcal L_{\rm order}+\lambda_{\rm adj}\mathcal L_{\rm adj}.
 \label{eq:router-losses}
\end{equation}
$\mathcal L_{\rm order}$ trains $R_e$ to follow the reference ordering. For $R_g$, $\mathcal L_{\rm reg}$ uses masked Huber regression to match predicted gain values to measured gains. $\mathcal L_{\rm order}$ matches the relative order of candidates under the same state $(S,A)$, so candidates with larger measured gains are ranked higher. The adjacency term $\mathcal L_{\rm adj}$ favors a candidate sharing an edge with $A$ over a nonadjacent candidate when both have positive, near-equal measured gains. This soft preference \textbf{encourages contiguous selections to reduce their outer boundary with the coded reconstruction}.

\paragraph{Cooperative router training.}
We jointly train the two routers through the cycle shown in \cref{fig:mechanisms}b. First, enhancement prefixes from the initial sender, together with exploration states, provide the training states for updating $R_g$. We then freeze $R_g$ and remeasure enhancement gains along the initial sender's trajectories using \cref{eq:sender-target}. These gains define updated reference bundle orderings, which we use to train $R_e$. We repeat this cycle to coordinate the two routers.

\subsection{Generator adaptation}
\label{sec:generator}

\begin{figure}[t]
  \centering
  \includegraphics[width=\linewidth]{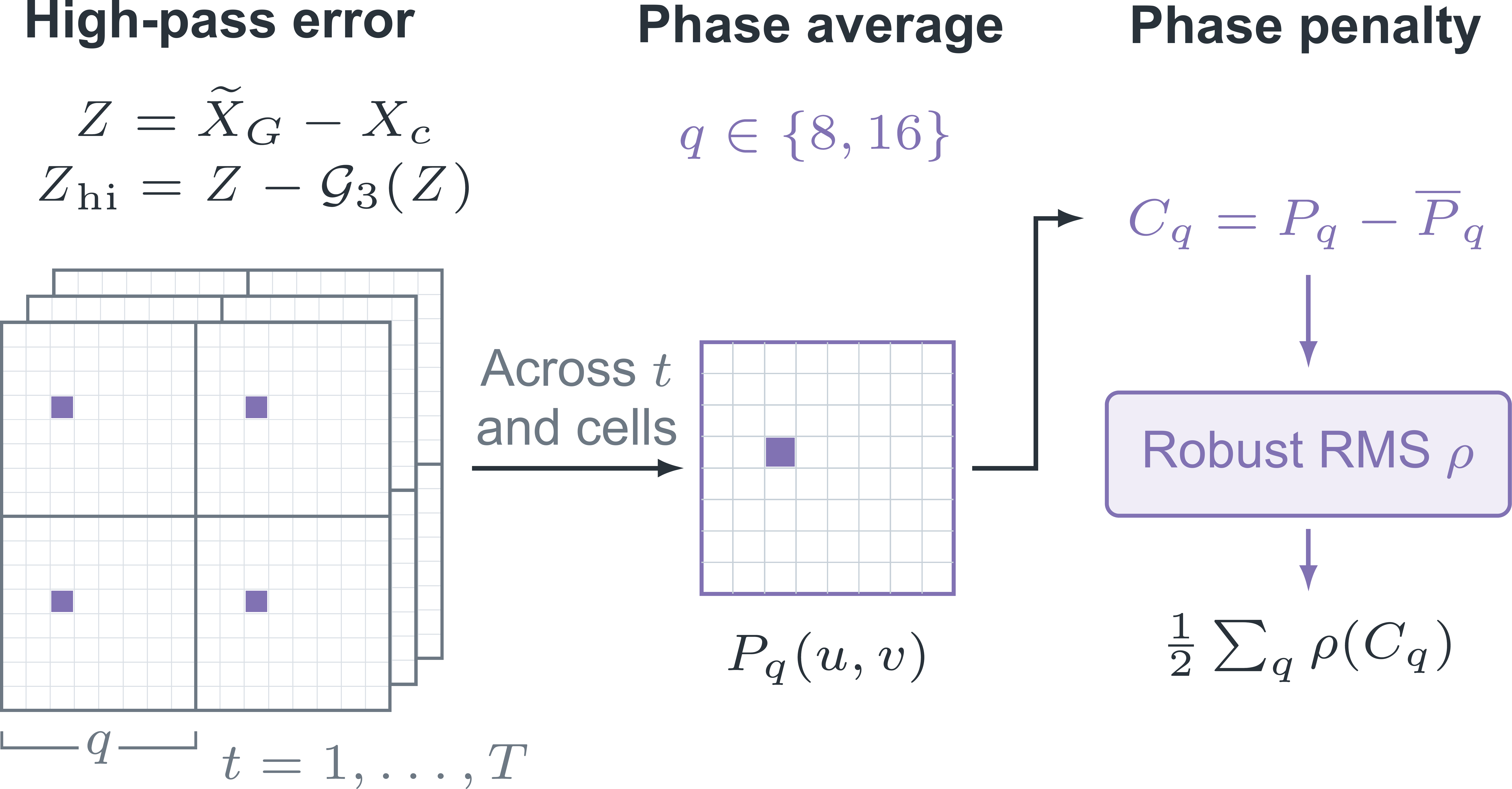}
  \caption{Phase loss penalizes phase-locked high-frequency reconstruction error. Colored squares indicate a shared within-cell phase ($q=8$ shown).}
  \label{fig:phase-loss}
\end{figure}

Fine-tuning a generative model to reconstructions from a codec such as DCVC-UF can produce high-frequency errors that repeat at the same positions within spatial grid cells (as shown in Sec 4.3). We introduce a phase loss, $\mathcal L_{\rm phase}$, to suppress these errors during generator fine-tuning. We fine-tune the generator with LoRA~\cite{lora} before training the routers and keep it frozen afterward.

As shown in \cref{fig:phase-loss}, we first compute the error $Z=\widetilde X_G-X_c$ between the generated core and its source crop, before fusion. We remove its low-frequency component using a Gaussian filter $\mathcal G_3$ with standard deviation 3 pixels:
\begin{equation}
 Z_{\rm hi}=Z-\mathcal G_3(Z).
\label{eq:phase-highpass}
\end{equation}
For each grid period $q\in\{8,16\}$, we group pixels by their position within a $q\times q$ cell. Averaging $Z_{\rm hi}$ at these positions across complete cells and frames gives a phase map $P_q$. Errors that repeat at the same within-cell positions remain in this average. We then subtract the mean over phase positions separately for each channel, giving $C_q=P_q-\operatorname{mean}_{\rm phase}(P_q)$. The loss measures the remaining variation with a smooth RMS penalty:
\begin{equation}
\mathcal L_{\rm phase}=\frac12\sum_{q\in\{8,16\}}
\left(\sqrt{\operatorname{mean}(C_q^2)+\epsilon^2}-\epsilon\right),
\label{eq:phase-loss}
\end{equation}
where the mean spans channels and phase positions, and $\epsilon=10^{-6}$. Because the loss operates on reconstruction error, it targets repeated errors rather than high-frequency texture in the source. \textbf{The complete generator fine-tuning design is provided in the supplementary material.}

\begin{figure*}[t]
  \centering
  \includegraphics[width=\textwidth]{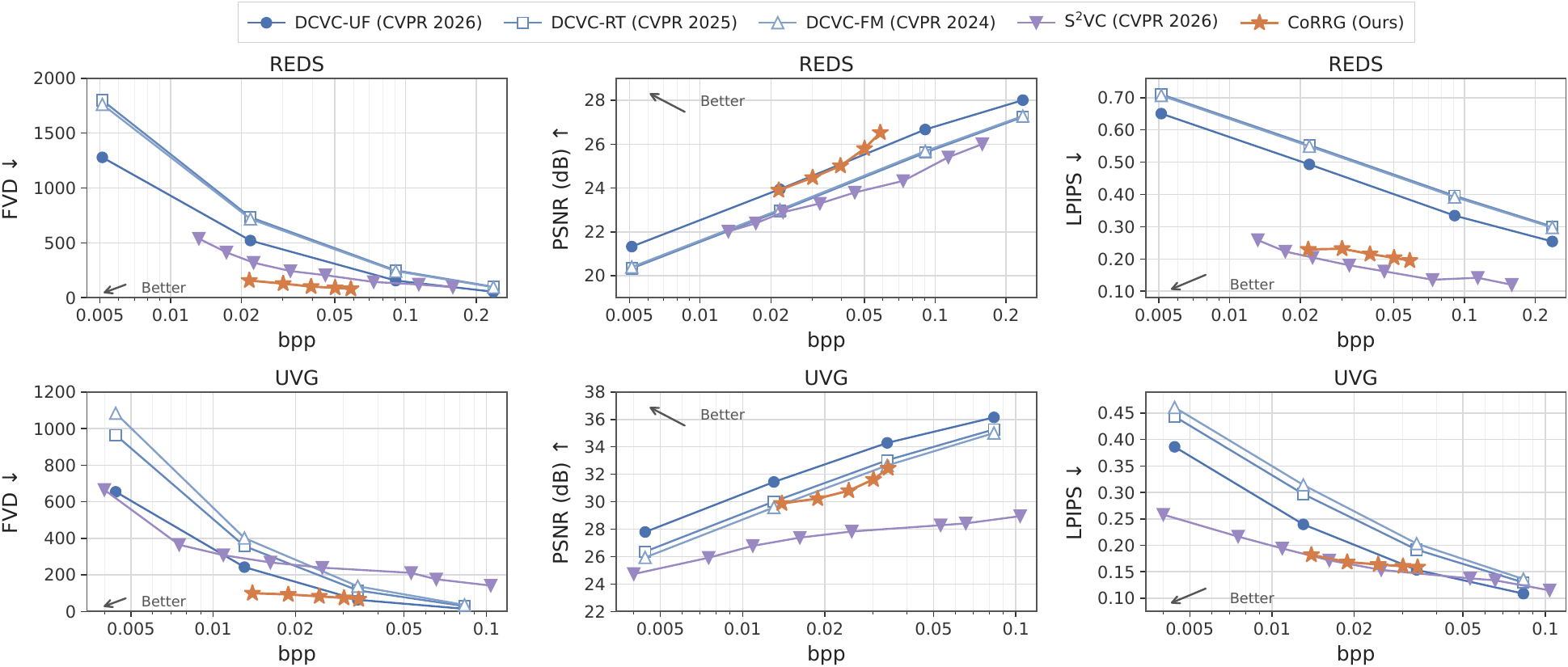}
  \caption{Rate--distortion curves. Arrows indicate better performance.}
  \label{fig:rdc}
\end{figure*}

\begin{figure*}[!t]
  \centering
  \includegraphics[width=\textwidth]{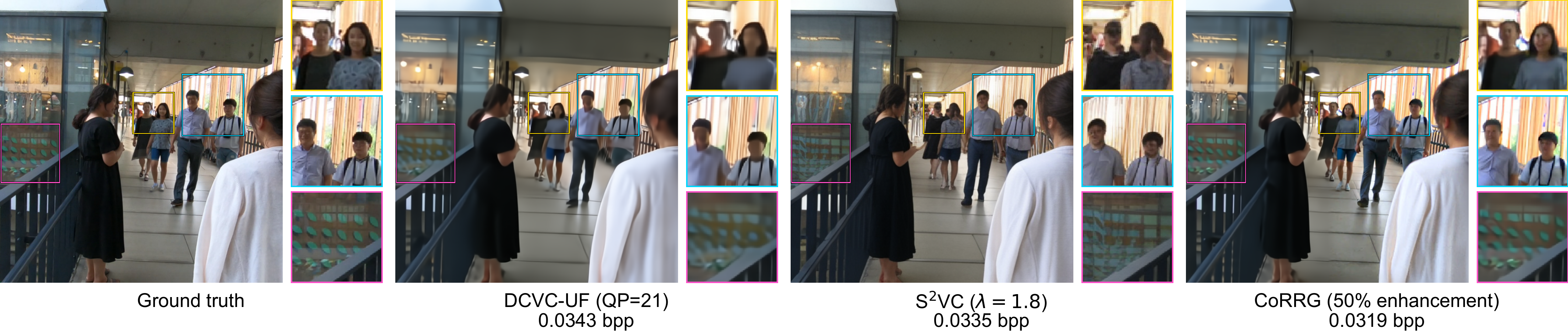}
  \caption{Visual comparison on REDS. Boxes highlight facial details and the shop-window pattern.}
  \label{fig:qualitative}
\end{figure*}

\section{Experiments}
\label{sec:experiments}

\subsection{Experimental Setup}
\label{sec:eval-setup}

We evaluate CoRRG's rate--distortion--compute trade-offs, the contribution of each design choice, and its scalability under real-world bandwidth traces.

\paragraph{Data and comparisons.}
We train CoRRG on the REDS training set~\cite{reds} and evaluate it on the REDS validation set and UVG~\cite{uvg}. Unless otherwise specified, input videos are cropped to a square and resized to $512\times512$. We compare CoRRG with distortion-oriented codecs DCVC-UF~\cite{dcvcuf}, DCVC-RT~\cite{dcvcrt2025}, and DCVC-FM~\cite{dcvcfm2024}, and the generative codec S$^2$VC~\cite{s2vc}. DCVC-UF and S$^2$VC represent recent advances in their respective categories: DCVC-UF is the backbone of our implementation, while S$^2$VC shares our goal of improving perceptual quality through generation. These comparisons help evaluate the trade-off between source fidelity and perceptual quality. \textbf{Details of the data and model are provided in the supplementary material.}

\paragraph{Implementation Details.}
Before splitting the coded representation into $B$ and $E$, we fix the DCVC-UF QPs to 32 for I-frames and 48 for P-frames. We use SeedVR2~\cite{seedvr2} with single-step inference in BF16 and LoRA rank 8 and strength 0.5. Training runs on an NVIDIA A800, while inference and all comparative experiments run on an NVIDIA RTX 4090 unless otherwise specified. We use 17-frame windows, each containing an initial I-frame and two 8-frame coding chunks. We use a $4\times4$ region grid and set $K=6$, $w=3$, and $\tau_G=8$ by default. The generator loss weights are $(\lambda_p,\lambda_t,\lambda_\phi)=(0.5,0.1,1)$. The velocity, clean-latent, and temporal latent terms use weights $(0.25,0.025,0.05)$, and the low-frequency and edge terms use $(0.1,0.05)$. Both routers use a pairwise ranking weight of $0.1$, and the LPIPS, PSNR, and temporal regression weights for $R_g$ are $(1,0.1,0.1)$. The phase loss uses $q\in\{8,16\}$ and $\epsilon=10^{-6}$, with a high-pass Gaussian standard deviation of 3 pixels and radius of 9 pixels. The context margin is 16 pixels per side. Fusion uses $\sigma=3$ pixels, low- and high-frequency transition widths of 24 and 8 pixels, a 24-pixel inner boundary band, and a 16-pixel feathering width. \textbf{Further training, generator, and fusion details are provided in the supplementary material.}

\subsection{Rate--Distortion--Compute Trade-offs}
\label{sec:rdc-results}

\paragraph{Quantitative performance.}
\Cref{fig:rdc} compares CoRRG with distortion-oriented and generative codecs on REDS and UVG. At comparable rates, CoRRG retains much of DCVC-UF's pixel fidelity while approaching the perceptual quality of S$^2$VC. Its PSNR curve stays close to DCVC-UF. Its LPIPS curve is much lower than DCVC-UF and close to S$^2$VC. These results show our balance between source fidelity and perceptual quality. CoRRG also achieves lower FVD than other methods across their overlapping bpp ranges on both datasets. Compared with S$^2$VC, CoRRG reduces FVD by an average of 52.0\% on REDS and 65.6\% on UVG over their common bpp ranges. The lower FVD means good overall video quality, taking both distortion and perceptual aspects into account.

CoRRG seems to cover a narrower bpp range in \cref{fig:rdc} because we fix the initial QPs and vary only the fraction of transmitted enhancement regions. This gives approximately linear rate adjustment, unlike the roughly exponential rate changes typically associated with varying QP. It provides fine-grained control within a network operating range. For substantially different bandwidths, the initial QPs can be changed to shift the overall bpp range. \textbf{It is shown in the supplementary material.}

\paragraph{Visual comparison.}
We add a visual comparison here to show LPIPS does not always represent the ability to preserve semantic information. Although CoRRG and S²VC achieve similar LPIPS scores in the quantitative results, CoRRG preserves semantic information much better. In \Cref{fig:qualitative}, DCVC-UF preserves the overall scene, but smooths facial features and other fine textures. S$^2$VC produces sharper-looking detail, but distorts the two faces on the right and \textbf{makes the two people on the left appear to face away from the camera rather than toward it}. It also disrupts the regular pattern below the shop window. CoRRG retains more visual detail than DCVC-UF, as well as preserving the people's facial features, their orientation, and the window pattern. \textbf{More visual examples are shown in the supplementary material.}

\paragraph{Computational cost.}
\Cref{tab:compute} compares CoRRG and S$^2$VC, two methods that use generative reconstruction. We report peak GPU memory and encoding and decoding speeds measured on an RTX 4090. CoRRG's receiver uses the same spatial allocation throughout each window. The selected keyframes are processed together as a lower-frame-rate video, and the remaining frames are reconstructed by interpolation. This reduces the number of frames processed by the generator while retaining the benefits of video input.

\begin{table}[tbp]
  \caption{Computational cost on an NVIDIA RTX 4090.}
  \label{tab:compute}
  \centering\small
  \setlength{\tabcolsep}{4pt}
  \begin{tabular}{@{}lccc@{}}
    \toprule
    Method & Peak (GiB) $\downarrow$ & Enc. (FPS) $\uparrow$ & Dec. (FPS) $\uparrow$ \\
    \midrule
    S$^2$VC & 8.28 & 5.2 & 5.6 \\
    CoRRG & 7.40 & 51.4 & 17.5 \\
    \bottomrule
  \end{tabular}

  \medskip
  \caption{Average reconstruction quality on REDS with learned and random regional allocation under the same enhancement and computation budgets (50\% enhancement regions, $K=6$).}
  \label{tab:ablation}
  \centering\small
  \setlength{\tabcolsep}{5pt}
  \begin{tabular}{@{}lccc@{}}
    \toprule
    Variant & PSNR (dB) $\uparrow$ & LPIPS $\downarrow$ & FVD $\downarrow$ \\
    \midrule
    Learned allocation & 25.01 & 0.215 & 101.10 \\
    Random allocation & 23.65 & 0.416 & 363.59 \\
    \bottomrule
  \end{tabular}
\end{table}

\subsection{Ablation Studies}
\label{sec:ablation-results}

We examine the base-enhancement split, learned allocation, phase loss, fusion, and generation budget. Default settings follow \cref{sec:eval-setup} unless specified. \textbf{Complete quantitative results and additional ablations (generation interval $\tau_G$, interpolation method) are provided in the supplementary material.}

\begin{figure}[tbp]
  \centering
  \includegraphics[width=\linewidth]{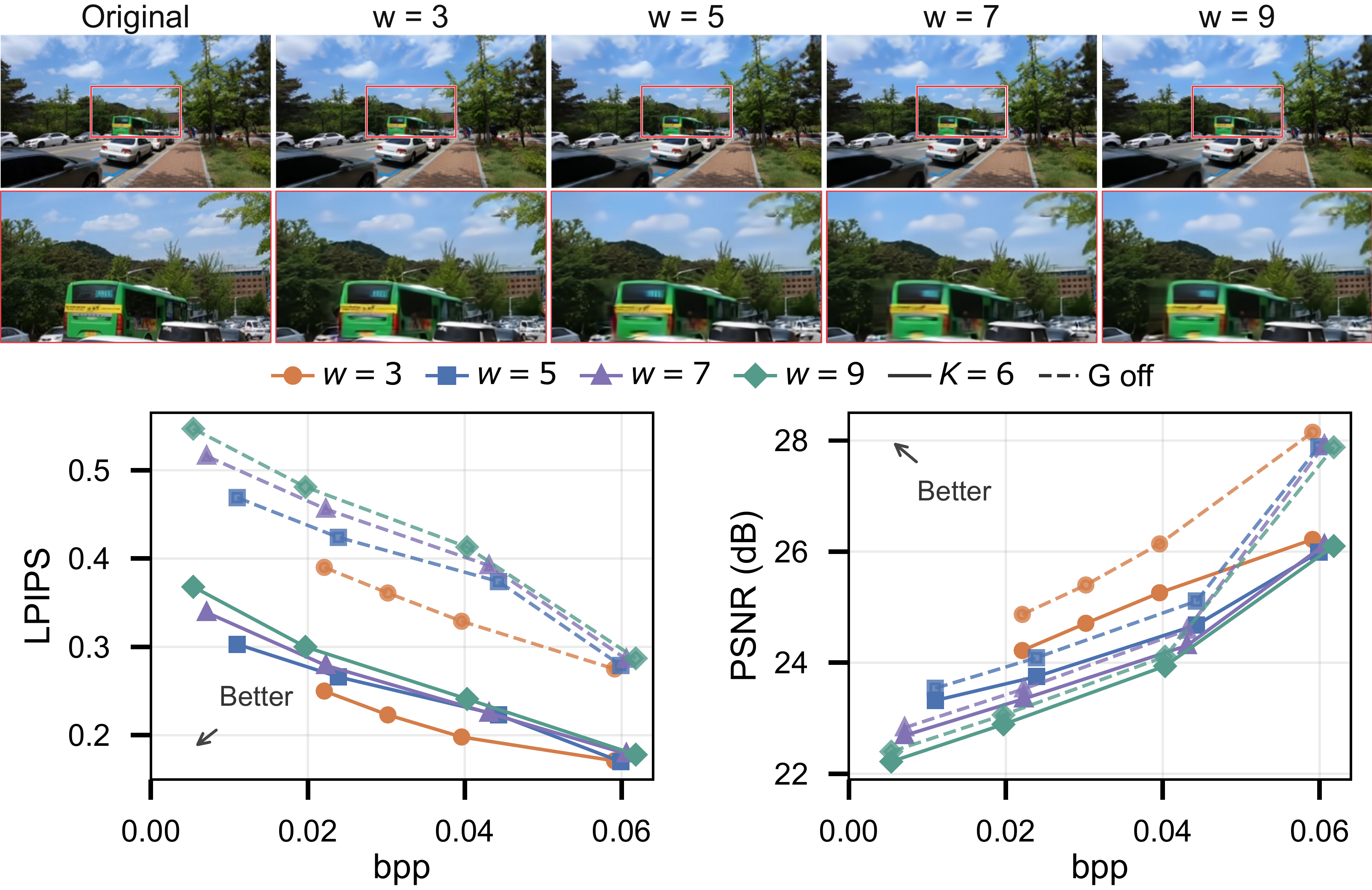}
  \caption{Effect of the split width $w$. Top: reconstructions and enlarged boxed regions. Bottom: rate--distortion curves with $K=6$ (solid) and generation disabled (dashed).}
  \label{fig:width-ablation}
\end{figure}

\paragraph{B-E split.}
We compare $w\in\{3,5,7,9\}$ by varying the enhancement budget and recording the actual transmitted bpp. \Cref{fig:width-ablation} includes results with $K=6$ and with generation disabled. Larger widths reduce the base-stream rate but leave less information in the base reconstruction. The visual examples show increasing blur in the bus and background details as $w$ grows. In the overlapping rate range, $w=3$ generally gives a better balance of PSNR and LPIPS, supporting its use as the default. Larger widths remain useful when a lower base rate is required. When all enhancements are received, the operating points lie close together in rate and quality across widths.

\begin{figure}[tbp]
  \centering
  \includegraphics[width=\linewidth]{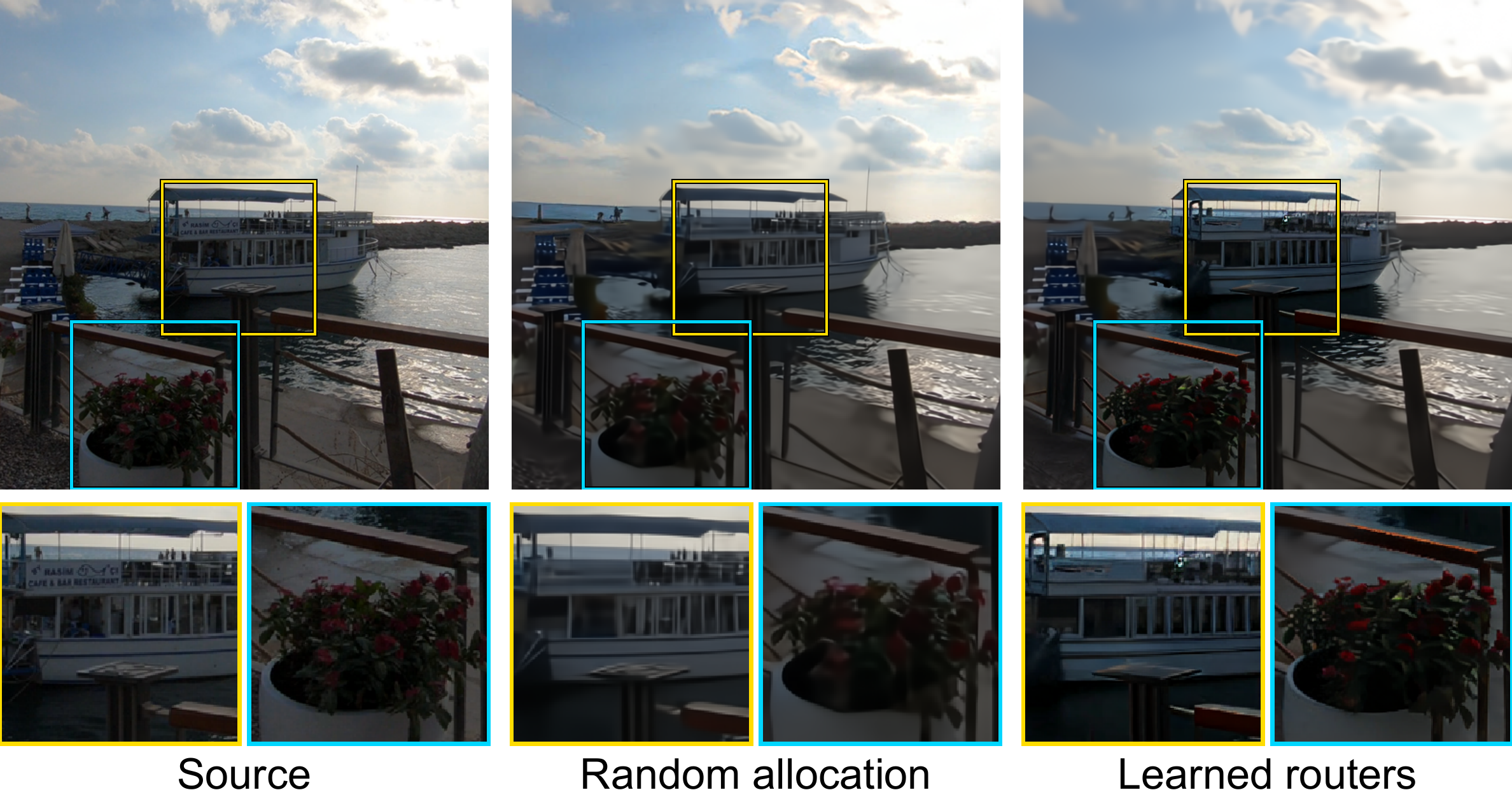}
  \caption{Reconstructions with random allocation (middle) and learned routers (right) on REDS. (same bpp, computation)}
  \label{fig:allocation-ablation}
\end{figure}

\paragraph{Learned regional allocation.}
We compare the learned routers with random regional selection on REDS under the same enhancement and computation budgets. \Cref{tab:ablation} shows that learned allocation improves PSNR and lowers both LPIPS and FVD. In \cref{fig:allocation-ablation}, learned allocation produces clearer boat railings and windows, along with more distinct leaves and flowers in the potted plant, than random allocation.

\begin{figure}[tbp]
  \centering
  \includegraphics[width=\linewidth]{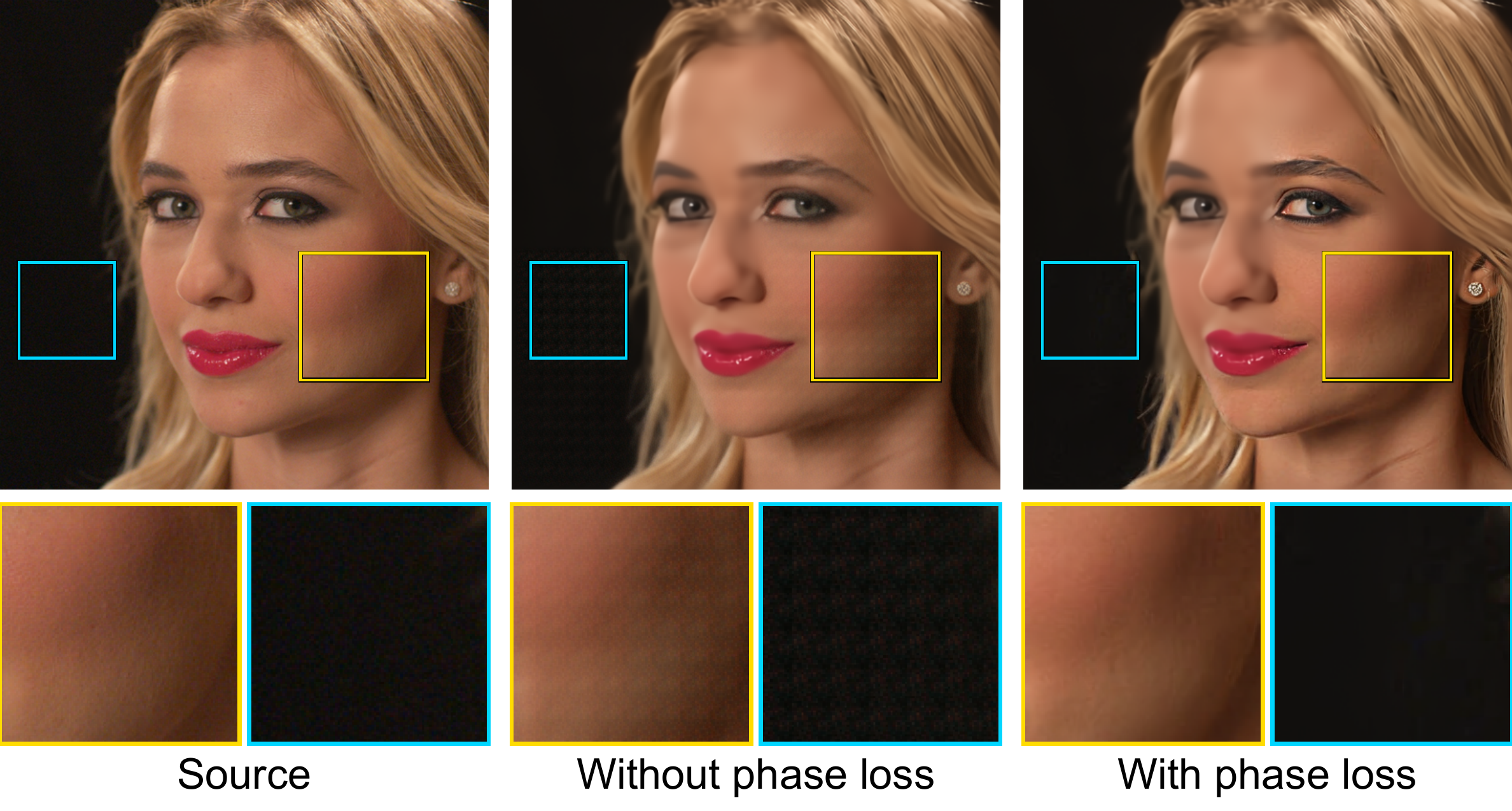}
  \caption{Reconstructions without the phase loss (middle) and with the phase loss (right). (same bpp, computation)}
  \label{fig:generation-ablation}
\end{figure}

\paragraph{Phase-error penalty.}
We fine-tune the generator with and without $\mathcal L_{\rm phase}$, keeping the remaining training and inference settings unchanged. \Cref{fig:generation-ablation} shows repeated high-frequency patterns in the reconstruction without the phase loss, especially around the face and dark background. Adding the loss reduces these patterns and produces a more consistent appearance. Its effect is most visible in the local crops, while the overall numerical metrics change little.

\begin{figure}[tbp]
  \centering
  \includegraphics[width=0.95\linewidth]{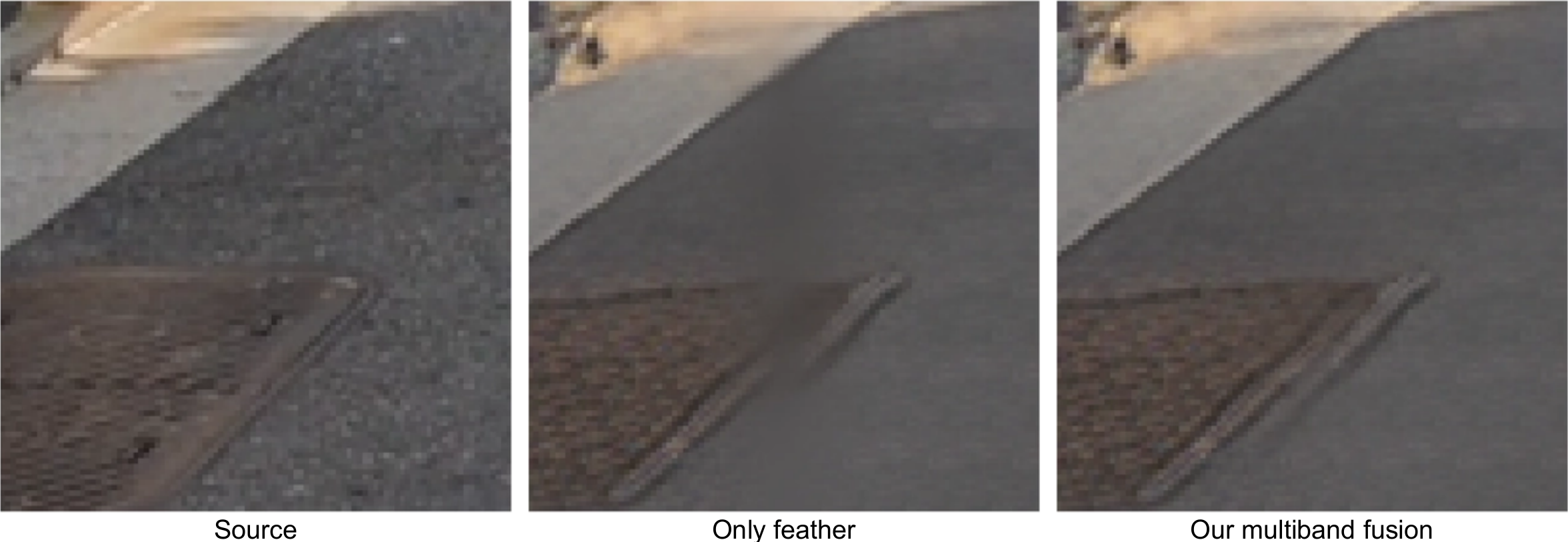}
  \caption{Reconstructions with feathering only (middle) and our multiband fusion (right). (zoomed, same bpp, computation)}
  \label{fig:fusion-ablation}
\end{figure}

\paragraph{Regional fusion.}
We compare feathering alone with our multiband fusion using the same coded reconstruction, selected regions, and generated outputs. In \cref{fig:fusion-ablation}, feathering leaves a horizontal brightness and texture transition near the manhole cover and road surface. Multiband fusion makes this transition more continuous and better preserves detail near the boundary. Our fusion uses fixed filtering, with no additional generator calls or learned fusion network.

\paragraph{Generation budget.}
We vary $K$ on the same received stream, with $w$ and $\tau_G$ fixed, and measure average reconstruction quality and decoding speed on REDS using an RTX 4090. As shown in \cref{tab:compute-ablation}, larger budgets improve LPIPS and FVD in most of the time, but reduce decoding speed because more regions are processed by the generator. This enables the receiver to adjust the quality--speed balance to its actual computation limits and latency requirements without changing the transmitted stream.

\begin{table}[t]
  \caption{Average reconstruction quality and decoding speed on REDS with different generation budgets $K$.}
  \label{tab:compute-ablation}
  \centering\small
  \setlength{\tabcolsep}{5pt}
  \begin{tabular}{@{}ccccc@{}}
    \toprule
    $K$ & PSNR (dB) $\uparrow$ & LPIPS $\downarrow$ & FVD $\downarrow$ & Dec. (FPS) $\uparrow$ \\
    \midrule
     0 & 23.20 & 0.282 & 156.57 & 38.2 \\
     4 & 23.47 & 0.247 & 128.29 & 21.9 \\
     8 & 24.09 & 0.223 & 100.07 & 14.8 \\
    12 & 24.65 & 0.204 &  89.99 & 11.5 \\
    16 & 24.50 & 0.195 &  79.66 &  9.2 \\
    \bottomrule
  \end{tabular}
\end{table}

\subsection{Real-World Trace Evaluation}
\label{sec:resource-results}

To show our scalable ability (which compared methods don't have), we test on REDS with real-world 4G traces~\cite{vanderhooft2016http2} and 3G traces~\cite{riiser2013commute}. All methods use pre-encoded streams, to eliminate the influence of encoding and decoding speed on the evaluation of transmission performance. Assuming a playback rate of 30 FPS, we set the transmission deadline for each video to $N/30$ seconds, where $N$ is the total number of frames. DCVC-UF and S$^2$VC select a fixed level using the full trace's average bandwidth, known in advance. CoRRG sends its base followed by ranked enhancements, using those fully received before the deadline without needing this average. \Cref{tab:realworld} reports mean quality and on-time video proportion across traces. The on-time proportion is the duration of decodable video received before this deadline divided by the total video duration. FVD, PSNR, and LPIPS evaluate only decodable portions received on time. \textbf{Complete per-trace results are provided in the supplementary material.}
\begin{table}[tbp]
  \caption{Real-trace average results on REDS. Only received-in-time frames are tested.}
  \label{tab:realworld}
  \centering\small
  \setlength{\tabcolsep}{3pt}
  \begin{tabular}{@{}lcccc@{}}
    \toprule
    Method & FVD $\downarrow$ & PSNR (dB) $\uparrow$ & LPIPS $\downarrow$ & \shortstack{On-time\\proportion (\%) $\uparrow$} \\
    \midrule
    DCVC-UF & 255.9 & 23.94 & 0.4730 & 82.2 \\
    S$^2$VC & 218.8 & 22.89 & 0.2230 & 86.8 \\
    CoRRG & 110.4 & 23.37 & 0.2581 & 100.0 \\
    \bottomrule
  \end{tabular}
\end{table}

\FloatBarrier
\section{Conclusion}
\label{sec:conclusion}
We presented \method, a scalable video streaming framework that coordinates regional coded refinement and generation on a shared base stream. Cooperative training connects sender-side enhancement ranking with receiver-side generation selection, without transmitting generation decisions. Experiments show a balance between source fidelity and perceptual quality, while visual comparisons demonstrate better preservation of important details than the state-of-the-art S$^2$VC. The ablations show the value of each part. Our method can easily adapt to different network conditions, latency requirements, and device constraints.

\paragraph{Limitations and future works.}
First, the base QPs and split width $w$ are currently set manually and remains fixed during streaming. Future work could combine adaptive bitrate (ABR) control with receiver resource estimates to adjust the split width, enhancement budget, and generation settings automatically as network and device conditions change. Second, since CoRRG builds on an existing codec rather than redesigning its architecture, extending the framework to stronger or lighter codecs and generators is a promising direction for future works.
\section*{LLM Usage Statement}
We used GPT-6 Astra to check grammar and formatting, verify anonymity for the review version, debug and reorganize the code, draft the README, and compute summaries from experimental outputs. We used GPT-5.6 Sol for an initial survey of related work.

{\small
\bibliographystyle{ieeenat_fullname_citeorder}
\bibliography{main}
}
\FloatBarrier
\appendix
\section*{Supplementary Material}
\makeatletter
\setlength{\@fptop}{0pt}
\setlength{\@fpsep}{5pt plus 1pt minus 1pt}
\makeatother
\setlength{\intextsep}{6pt plus 1pt minus 1pt}
\setlength{\textfloatsep}{8pt plus 1pt minus 1pt}
\setlength{\floatsep}{6pt plus 1pt minus 1pt}

\section{Probability Model and Bitstream Details}
\label{sec:supp-bitstream}

\subsection{Finite symbol ranges}

For integer symbol $n$, odd width $w$, and shared probability/reference context $h$, the split in \cref{eq:split} is
\begin{equation}
 c_w(n)=\left\lfloor\frac{n+\lfloor w/2\rfloor}{w}\right\rfloor,
 \qquad r_w(n)=n-wc_w(n).
 \label{eq:supp-split}
\end{equation}
For a coded symbol range $\mathcal N$, define the valid interval
\begin{equation}
 I_w(c)=\{n\in\mathcal N:c_w(n)=c\}.
\end{equation}
This definition clips intervals at the ends of the symbol range. The base reconstruction uses the midpoint of the valid interval, with a shared integer rounding rule. Refinement recovers the exact integer as $n=wc+r$. For example, with $w=3$, the symbol $n=7$ belongs to $\{5,6,7\}$. The base representative is $6$, and the refinement $r=1$ recovers $7$.

The base and conditional refinement probabilities are
\begin{align}
 p_C(c\mid h)&=\sum_{n\in I_w(c)}p_N(n\mid h),\\
 p_R(r\mid c,h)&=\frac{p_N(wc+r\mid h)}{p_C(c\mid h)}.
 \label{eq:supp-probability}
\end{align}
Their product equals $p_N(n\mid h)$ for a valid symbol. Hence, the ideal code length satisfies
\begin{equation}
\begin{split}
 -\log_2 p_N(n\mid h)
 ={}&-\log_2 p_C(c\mid h)\\
 &-\log_2 p_R(r\mid c,h).
\end{split}
\end{equation}
The coder constructs coarse and fine integer CDFs from Gaussian interval masses under the same base-reference context $h$, then codes symbols with range asymmetric numeral systems (rANS). Actual file lengths include integer-CDF effects, packet boundaries, and headers.

\subsection{Packets and complete prefixes}

The stream profile in \cref{sec:eval-setup} has at most sixteen regional bundles, each containing two packets addressed by chunk and region.

\begin{table}[!htbp]
\centering
\caption{Byte fields of the stream profile. The inner base stream includes its own metadata and coded payload.}
\label{tab:supp-packets}
\small
\begin{tabular}{@{}p{0.47\linewidth}p{0.46\linewidth}@{}}
\toprule
Component & Size or contents\\
\midrule
Receiver wrapper & 121 bytes\\
Region-stream wrapper & 45 bytes\\
Inner base stream & Variable length\\
Enhancement chunk address & 1 byte\\
Enhancement region address & 1 byte\\
Enhancement payload length & 4 bytes\\
Enhancement checksum & 16 bytes\\
Enhancement payload & Conditional rANS bytes\\
\bottomrule
\end{tabular}
\end{table}

The receiver wrapper identifies the execution profile, receiver and generation assets, seed, and generation limit.

Let $\mathcal P(S)$ denote all packets in selected bundles $S$. The complete file length is
\begin{equation}
\begin{split}
R_{\mathrm{bytes}}={}&121+45+|B_{\mathrm{inner}}|\\
&+\sum_{p\in\mathcal P(S)}(22+|E_p|).
\end{split}
\label{eq:supp-bytes}
\end{equation}
Evaluation uses the saved file length, with internal base headers counted once in $|B_{\mathrm{inner}}|$. Any video-specific asset sent to the receiver is included in the transmission cost.

Before applying a packet, the parser checks its base identity, length, and checksum. With incomplete-tail parsing enabled, it retains earlier complete packets and discards an incomplete tail. Conflicting duplicate addresses and damaged payloads are rejected.

\section{Fixed Multiband Fusion}
\label{sec:supp-fusion}

The following weights implement overlap averaging and boundary replacement for the fusion rule in \cref{sec:fusion}.

Let $Z_i$ denote the generated output on core $C_i$ and its halo crop. For a pixel $p$ in that crop, let $s_i(p)$ be the minimum signed distance to the four core sides, positive inside the core. The overlap weight is $a_i(p)=\operatorname{clip}((s_i(p)+16)/32,0,1)$, and is zero outside the crop. We form
\begin{equation}
\delta(p)=\frac{\sum_{i\in A}a_i(p)\bigl(Z_i(p)-Y_S(p)\bigr)}{\max\bigl(\sum_{i\in A}a_i(p),10^{-8}\bigr)}.
\label{eq:supp-residual}
\end{equation}
The weights are shared across frames and channels. Its low- and high-frequency parts are
\begin{equation}
L=\mathcal G_\sigma(\delta),\qquad H_\delta=\delta-L.
\end{equation}
Gaussian smoothing uses spatial standard deviation $\sigma=3$ pixels with nearest-value boundary padding; time and channel axes are not smoothed. Let $\Omega$ mark pixels less than 24 pixels inside the boundary of each selected core. The blend is
\begin{equation}
\begin{split}
\widehat X={}&(1-\Omega)\widehat X_{\mathrm{feather}}\\
&+\Omega\left(Y_S+\alpha_L L+\alpha_H H_\delta\right).
\end{split}
\label{eq:supp-fusion}
\end{equation}
Let $d(p)$ be the nonnegative interior Euclidean distance transform of the selected-core union, minus one pixel so its outermost pixels have distance zero. The weights are $\alpha_L(p)=\operatorname{clip}(d(p)/24,0,1)$ and $\alpha_H(p)=\operatorname{clip}(d(p)/8,0,1)$. The low- and high-frequency transition scales are 24 and 8 pixels. The replacement mask $\Omega$ follows individual core boundaries; the attenuation weights follow the union boundary. The baseline $\widehat X_{\rm feather}$ uses a 16-pixel linear inner-core ramp from $Y_S$ to the generated core. Pixels outside $\Omega$ retain this baseline, including unchanged generated interiors. RGB outputs are rounded and clipped to the 8-bit range. No blend mask is transmitted.

\section{Router Supervision and Cooperative Training}
\label{sec:supp-training}

\subsection{Distortion and gain targets}
In \cref{eq:sender-target,eq:receiver-target}, $D$ compares the source window with the final fused output. A positive difference means that adding the bundle or generating the region reduces distortion.

\subsection{Router inputs and supervision}

The sender router receives the source window and enhancement bundles. It predicts all scores once and ranks the bundles by descending score, as in the main paper. It does not reconstruct the video during inference. The receiver uses the base reconstruction, the received reconstruction, enhancement coverage, and the selected generation set. Visual features are cached while selected-set and four-neighbor features are updated after each choice. The same allocation is used throughout the 17-frame window.

Sender labels are reference orderings constructed offline from the final-output gains. At each label-construction step, the receiver is run with and without a candidate enhancement under a fixed reference generation budget. The resulting sequence supervises the sender's single-pass ranking. Receiver labels remain signed gains conditioned on the current enhancement and generation selections.

For the receiver, let $m\in\{\mathrm{LPIPS},\mathrm{PSNR},\mathrm{temp}\}$ index the gain targets, and let $s_m>0$ be their training-set normalization scales. Writing $\mathcal M$ for measured state--candidate pairs, the regression objective can be expressed as
\begin{equation}
 \mathcal L_{\rm reg}=\sum_m\omega_m\operatorname{mean}_{(S,A,i)\in\mathcal M}
 \rho\!\left(\frac{\widehat\Delta_{i,m}-\Delta_{i,m}}{s_m}\right),
\end{equation}
where $\rho$ is the Huber loss and $(\omega_{\rm LPIPS},\omega_{\rm PSNR},\omega_{\rm temp})=(1,0.1,0.1)$. Unmeasured candidates are excluded, rather than assigned zero gain. The normalization scales are estimated from training data and kept fixed for validation.

The ranking objective compares candidates measured in the same state. The adjacency term uses a narrower set of pairs: both candidates must have positive, near-equal measured gains, and only one shares a four-neighbor edge with the selected set $A$. It favors that adjacent candidate. No adjacency pair exists when $A=\varnothing$. This preference is intended to reduce the outer boundary of the selected-core union. The receiver stops at $K$ regions or when no positive predicted gain remains.

\subsection{Cooperative training}

The generator is fine-tuned first and then frozen during router training. Each cooperative cycle updates the receiver on sender-produced enhancement prefixes and exploration states. The updated receiver is then frozen while enhancement gains are remeasured along sender trajectories. These gains produce new reference orderings for training the sender. The cycle is repeated as described in the main paper.

\section{Generator Adaptation}
\label{sec:supp-generator}

\subsection{Generator configuration}

We use single-step SeedVR2 with BF16 execution, LoRA rank 8, and LoRA strength 0.5. Training uses an NVIDIA A800, and evaluation uses an NVIDIA RTX 4090 unless stated otherwise. The default settings are $w=3$, $K=6$, and $\tau_G=8$. The split width stays fixed during streaming. A $4\times4$ grid on a $512\times512$ frame gives $128\times128$ cores. A 16-pixel context margin on each side gives a $160\times160$ generator crop.

For each selected region, keyframes from the same 17-frame window are passed together to the generator as a lower-frame-rate video. Linear interpolation fills the intervening frames. The allocation is shared within the window, and interpolation does not cross its boundary. With the default interval, the endpoint-inclusive keyframes are at frame indices 0, 8, and 16.

\subsection{Fine-tuning objective}

The complete objective is
\begin{equation}
\begin{split}
 \mathcal L_G={}&\mathcal L_{\rm latent}+0.5\mathcal L_{\rm LPIPS}
 +\mathcal L_{\rm spatial}\\
 &+0.1\mathcal L_{\rm temporal}+\mathcal L_{\rm phase}.
\end{split}
\label{eq:generator-loss}
\end{equation}
Let $\widehat v,v$ be predicted and target velocities, and let $\widehat z,z$ be predicted clean and source latents. Denote adjacent-frame differences by $\nabla_t$. The latent terms are
\begin{equation}
\begin{split}
 \mathcal L_{\rm latent}={}&0.25\operatorname{MSE}(\widehat v,v)
 +0.025\operatorname{MAE}(\widehat z,z)\\
 &+0.05\operatorname{MSE}(\nabla_t\widehat z,\nabla_t z).
\end{split}
\end{equation}
Here, MSE and MAE denote mean squared and mean absolute error over the corresponding tensor entries. Let $\widetilde X_G$ and $X_c$ denote generated and source RGB cores, $\mathcal A$ the spatial averaging operator, and $\nabla_{xy}$ the horizontal and vertical finite differences. Then
\begin{equation}
\begin{split}
 \mathcal L_{\rm spatial}={}&0.1\operatorname{MAE}(\mathcal A(\widetilde X_G),\mathcal A(X_c))\\
 &+0.05\operatorname{MAE}(\nabla_{xy}\widetilde X_G,\nabla_{xy}X_c),\\
 \mathcal L_{\rm temporal}={}&\operatorname{MAE}(\nabla_t\widetilde X_G,\nabla_t X_c).
\end{split}
\end{equation}
LPIPS is evaluated between generated and source core images. Image losses act before fusion; the surrounding margin supplies context. Latent losses cover the processing window.

\paragraph{Phase-loss implementation.}
Source RGB is scaled to $[-1,1]$, and predictions use the same scale without clipping before the loss. The high-pass Gaussian has standard deviation 3 pixels, radius 9 pixels, and reflection padding. It is separable and applied independently to each frame and channel. For each period $q\in\{8,16\}$, phase averaging uses complete $q\times q$ cells and averages across frames. The phase map is centered over its spatial phase positions separately for each channel. The smooth RMS penalty uses $\epsilon=10^{-6}$. Its weight in the complete objective is 1.

\section{Data and Model Settings}
\label{sec:supp-protocol}

Input frames are cropped to a square and resized to $512\times512$, as in the main experiments. The routing window contains an initial I-frame followed by two 8-frame coding chunks. Training and evaluation splits are kept separate.

DCVC-UF supplies the coded representation, and SeedVR2 supplies the generation backbone. We compare with DCVC-UF, DCVC-RT, DCVC-FM, and S$^2$VC under the settings reported in the main paper. Generator settings and fine-tuning losses are given above. The measured rate is $8R_{\rm bytes}/(THW)$ for $T$ reconstructed frames of size $H\times W$, using complete saved stream lengths, including headers. Frame counts and temporal sampling must match when comparing a particular operating point.

\section{Rate--Distortion Results and Visual Comparisons}

\subsection{Mean bpp and quality at different initial QPs}
We compare three initial I-/P-frame QP pairs on REDS. The default pair is 32/48. \Cref{tab:supp-qp-range} reports mean bpp and reconstruction quality for each pair when eight enhancement bundles are transmitted ($m=8$).

\begin{table}[!htbp]
\centering\small
\setlength{\tabcolsep}{2pt}
\caption{Mean bpp and reconstruction quality on REDS at $m=8$ for three initial I-/P-frame QP pairs. Bitrates include stream and packet headers.}
\label{tab:supp-qp-range}
\begin{tabular}{@{}lcccc@{}}
\toprule
I/P QP & Mean bpp & PSNR (dB) $\uparrow$ & LPIPS $\downarrow$ & FVD $\downarrow$\\
\midrule
16/32 & 0.01530 & 24.257 & 0.2876 & 206.04\\
32/48 & 0.03958 & 25.006 & 0.2152 & 101.10\\
47/63 & 0.09233 & 25.296 & 0.1762 & 82.49\\
\bottomrule
\end{tabular}
\end{table}

\subsection{Additional visual examples}

\Cref{fig:supp-visual} (at the end of this supplementary material) compares the same full frame across all four methods. These examples complement the main paper's comparison of source detail and generated texture.

\enlargethispage{-10pt}
\section{Additional ablations}
The interval $\tau_G$ controls which frames the generator processes within each selected region. Linear interpolation is the default reconstruction rule between generated keyframes.

\begingroup
\newcommand{\FigRowImage}[1]{\includegraphics[width=\linewidth]{figures/fig11_rows/row#1.jpg}}
\newcommand{\FigRow}[1]{\noindent\FigRowImage{#1}\par\vspace{3pt}\nointerlineskip}
\newcommand{\FigMethod}[1]{\makebox[.244346734\linewidth][c]{#1}}
\newcommand{\FigMethodGap}{\hspace{.007537688\linewidth}}
\newcommand{\FigMethods}{%
  \noindent\makebox[\linewidth][c]{\small\sffamily
    \FigMethod{Ground truth}\FigMethodGap
    \FigMethod{DCVC-UF (QP = 21)}\FigMethodGap
    \FigMethod{S$^2$VC ($\lambda = 1.8$)}\FigMethodGap
    \FigMethod{CoRRG ($m = 8$, $K = 6$)}}\par
}
\begin{figure*}[!b]
\centering
\FigRow{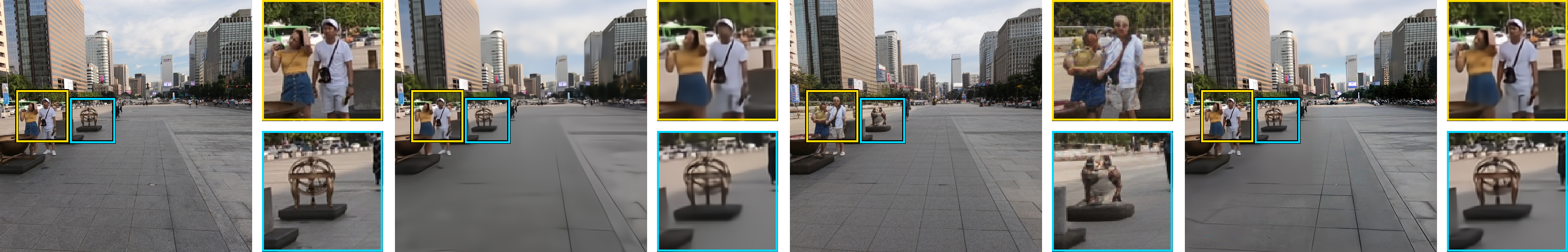}
\FigRow{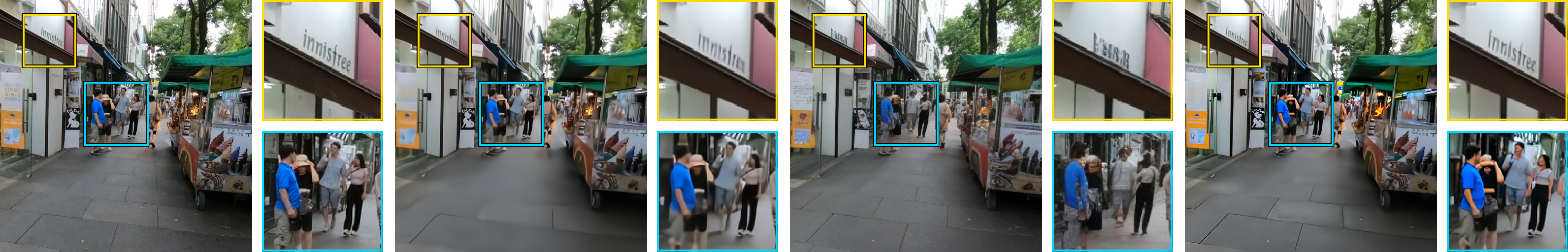}
\FigRow{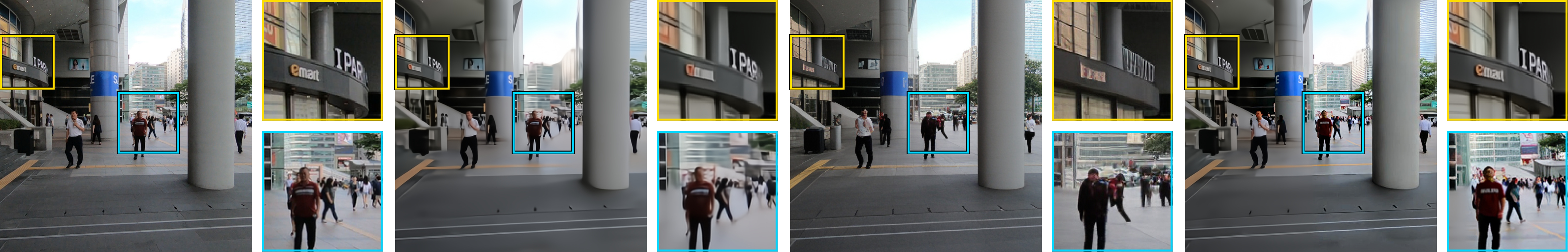}
\FigMethods
\caption{Additional visual comparisons on REDS. The boxed regions are enlarged to the right of each frame.}
\label{fig:supp-visual}
\end{figure*}

\paragraph{Generation interval.}
At the default $\tau_G=8$, the generator processes frames 0, 8, and 16 of each 17-frame window. \Cref{tab:supp-interval} compares intervals at a fixed received stream, region selection, and interpolation rule.

\begin{table}[!htbp]
\centering\small
\caption{Reconstruction quality and decoding speed by generation interval.}
\label{tab:supp-interval}
\begin{tabular}{@{}ccccc@{}}
\toprule
$\tau_G$ & PSNR & LPIPS & FVD & Dec. (FPS)\\
\midrule
1 & 27.64 & 0.1816 & 70.87 & 3.2\\
2 & 27.44 & 0.1851 & 84.90 & 5.9\\
4 & 26.40 & 0.1943 & 97.18 & 10.8\\
8 (default) & 25.01 & 0.2152 & 101.10 & 17.5\\
16 & 23.28 & 0.2236 & 125.19 & 23.1\\
\bottomrule
\end{tabular}
\end{table}

\paragraph{Intermediate-frame reconstruction.}
At a fixed interval, different interpolation rules can use the same generated keyframes. This comparison isolates how each rule reconstructs the frames between them (\cref{tab:supp-interpolation}).

\begin{table}[!htbp]
\centering\small
\caption{Reconstruction quality and decoding speed by different methods at a fixed interval.}
\label{tab:supp-interpolation}
\setlength{\tabcolsep}{5.8pt}
\begin{tabular}{@{}lcccc@{}}
\toprule
Method & PSNR & LPIPS & FVD & Dec. (FPS)\\
\midrule
Linear & 25.01 & 0.2152 & 101.10 & 17.5\\
Remain last update & 21.98 & 0.2413 & 245.01 & 17.9\\
Generate every frame & 27.64 & 0.1816 & 70.87 & 3.2\\
\bottomrule
\end{tabular}
\end{table}

\begin{samepage}
\section{Real-World Bandwidth Traces}

\Cref{tab:supp-trace-methods} lists the per-trace measurements underlying the means in \cref{tab:realworld}. As in the main evaluation, FVD, PSNR, and LPIPS use only the decodable portion received by the playback deadline.
\end{samepage}

\begin{table}[!t]
\centering\small
\setlength{\tabcolsep}{2pt}
\caption{Per-trace measurements for the REDS averages in \cref{tab:realworld}.}
\label{tab:supp-trace-methods}
\begin{tabular}{@{}llcccc@{}}
\toprule
Trace & Method & FVD $\downarrow$ & \shortstack{PSNR $\uparrow$} & LPIPS $\downarrow$ & \shortstack{On-time\\proportion\\(\%) $\uparrow$}\\
\midrule
\multirow{3}{*}{4G Car} & DCVC-UF & 245.0 & 24.02 & 0.4634 & 85.3\\
 & S$^2$VC & 209.5 & 22.97 & 0.2185 & 91.7\\
 & CoRRG & 104.8 & 23.47 & 0.2519 & 100.0\\
\addlinespace[2pt]
\multirow{3}{*}{4G Bus} & DCVC-UF & 249.7 & 23.98 & 0.4682 & 83.9\\
 & S$^2$VC & 213.5 & 22.93 & 0.2207 & 87.5\\
 & CoRRG & 107.2 & 23.42 & 0.2550 & 100.0\\
\addlinespace[2pt]
\multirow{3}{*}{4G Tram} & DCVC-UF & 256.3 & 23.92 & 0.4746 & 79.8\\
 & S$^2$VC & 219.1 & 22.87 & 0.2238 & 86.0\\
 & CoRRG & 110.6 & 23.35 & 0.2592 & 100.0\\
\addlinespace[2pt]
\multirow{3}{*}{4G Walking} & DCVC-UF & 227.6 & 24.20 & 0.4451 & 90.3\\
 & S$^2$VC & 194.6 & 23.15 & 0.2098 & 93.2\\
 & CoRRG & 95.8 & 23.68 & 0.2397 & 100.0\\
\addlinespace[2pt]
\multirow{3}{*}{4G Bicycle} & DCVC-UF & 233.2 & 24.14 & 0.4511 & 88.6\\
 & S$^2$VC & 199.4 & 23.09 & 0.2127 & 89.1\\
 & CoRRG & 98.6 & 23.61 & 0.2437 & 100.0\\
\addlinespace[2pt]
\multirow{3}{*}{4G Train} & DCVC-UF & 263.0 & 23.86 & 0.4812 & 81.4\\
 & S$^2$VC & 224.9 & 22.81 & 0.2269 & 85.3\\
 & CoRRG & 114.1 & 23.27 & 0.2635 & 100.0\\
\addlinespace[2pt]
\multirow{3}{*}{3G Train} & DCVC-UF & 316.5 & 23.46 & 0.5274 & 66.1\\
 & S$^2$VC & 270.6 & 22.41 & 0.2486 & 74.8\\
 & CoRRG & 141.7 & 22.79 & 0.2937 & 100.0\\
\bottomrule
\end{tabular}
\end{table}

\begin{figure*}[p]
\centering
\makeatletter
\caption@reset@continuedfloat{figure}
\makeatother
\ContinuedFloat
\FigRow{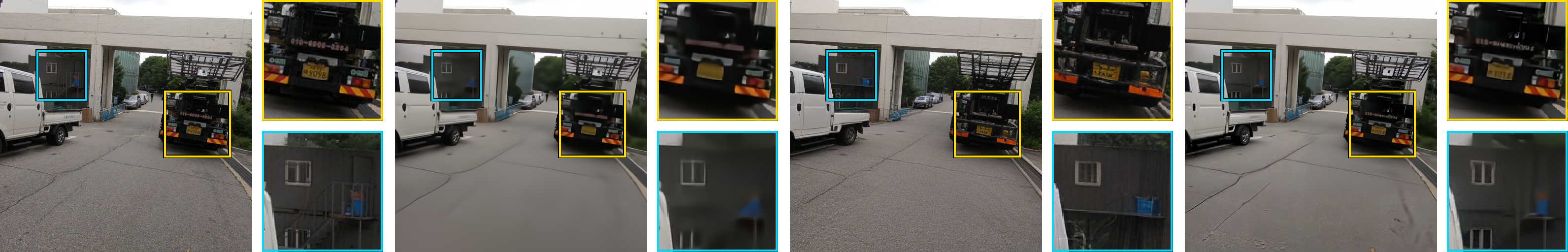}
\FigRow{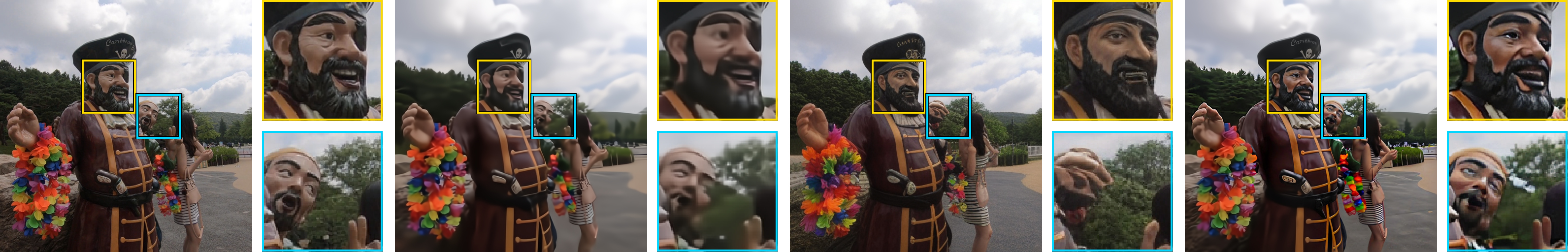}
\FigRow{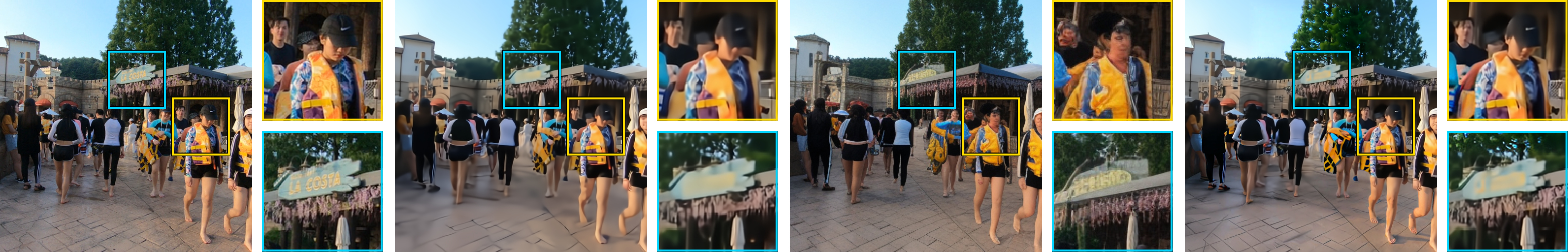}
\FigRow{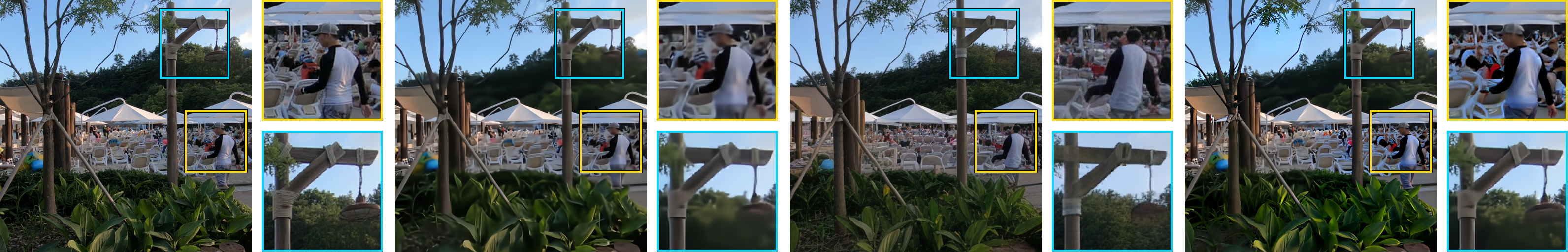}
\FigRow{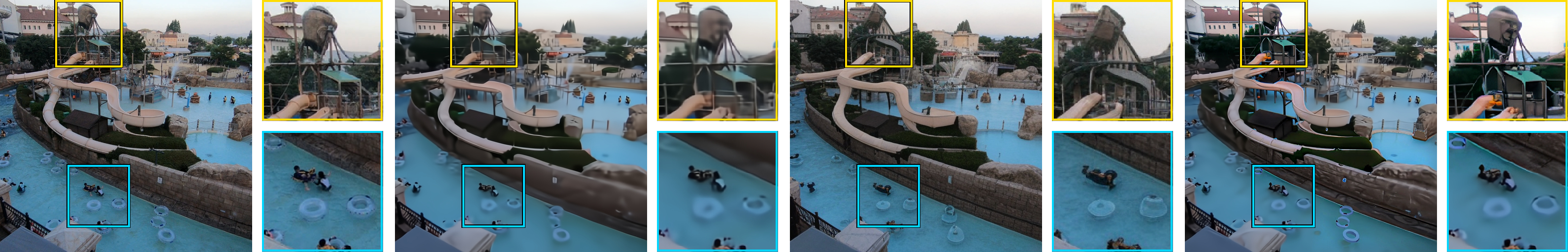}
\FigRow{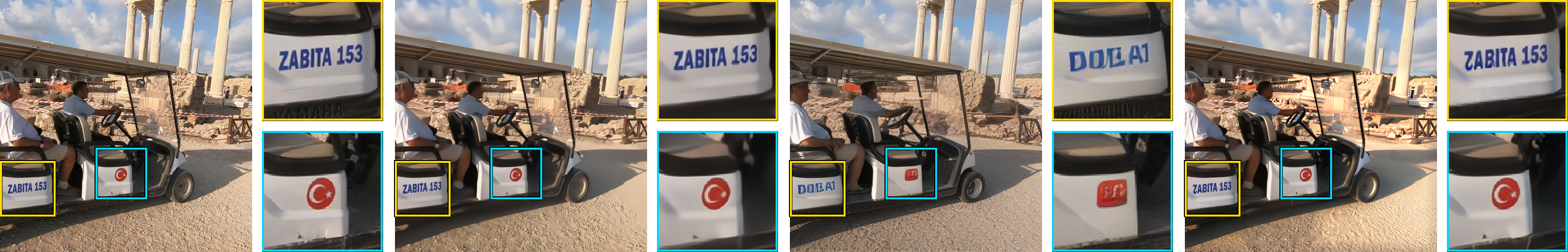}
\FigMethods
\caption[]{Additional visual comparisons on REDS (continued).}
\end{figure*}

\begin{figure*}[p]
\centering
\ContinuedFloat
\FigRow{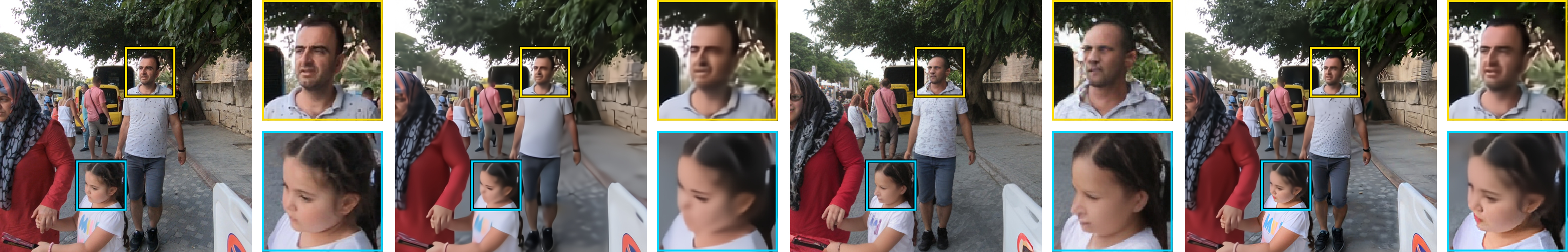}
\FigRow{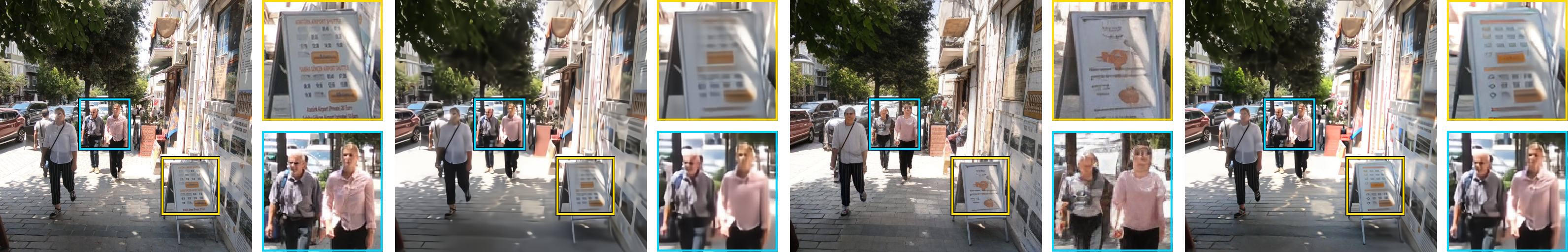}
\FigRow{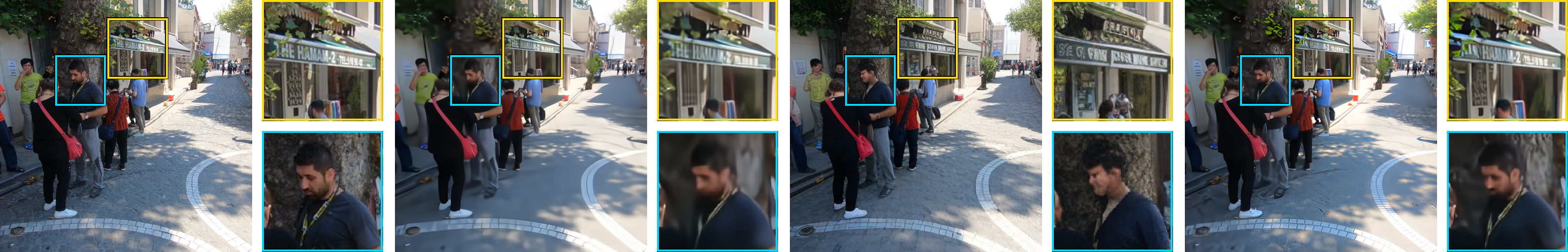}
\FigRow{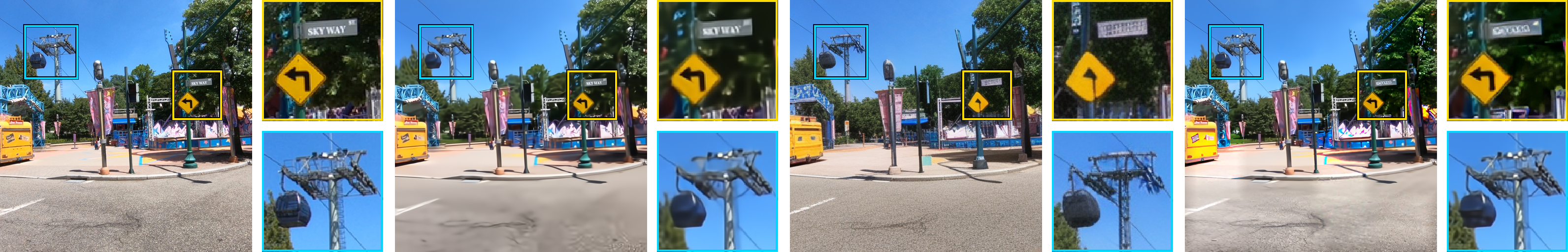}
\FigRow{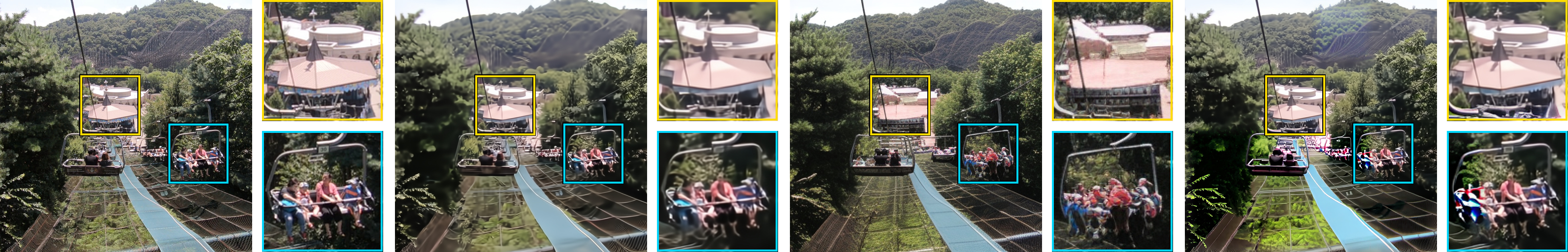}
\FigRow{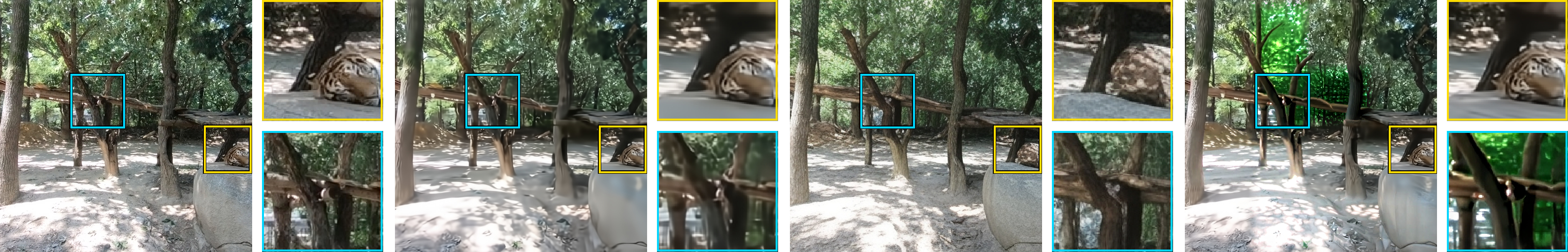}
\FigMethods
\caption[]{Additional visual comparisons on REDS (continued).}
\end{figure*}

\begin{figure*}[p]
\centering
\ContinuedFloat
\FigRow{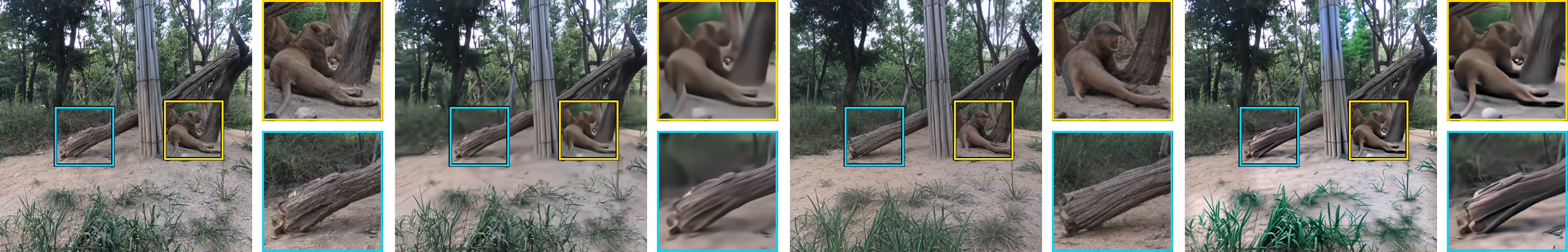}
\FigRow{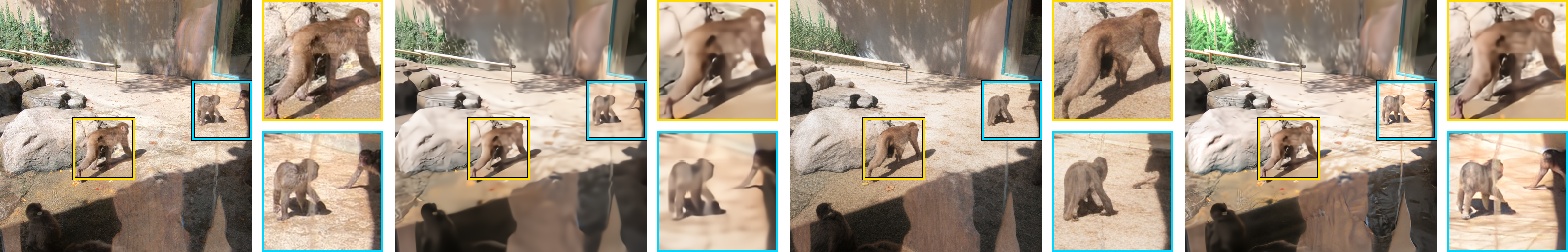}
\FigRow{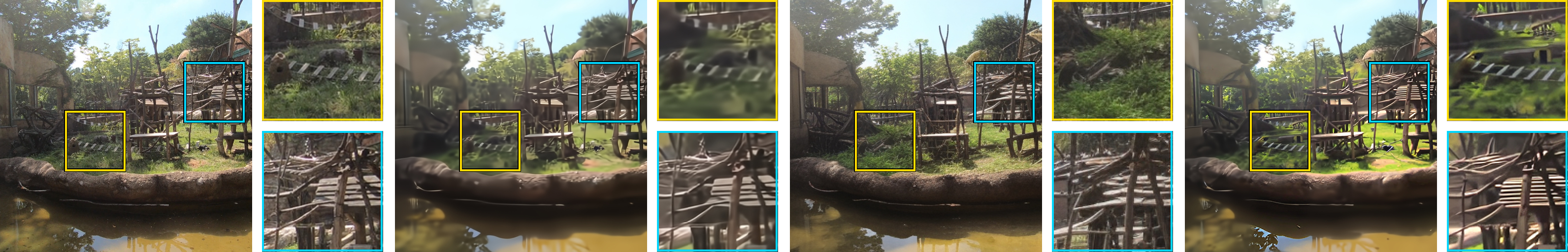}
\FigRow{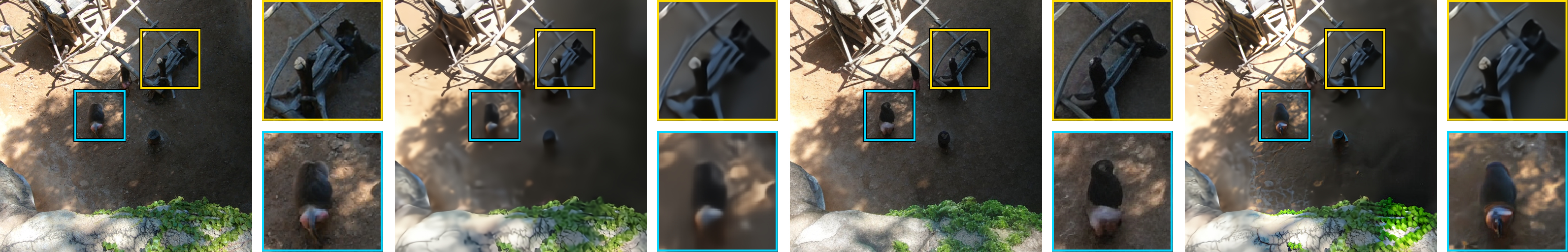}
\FigRow{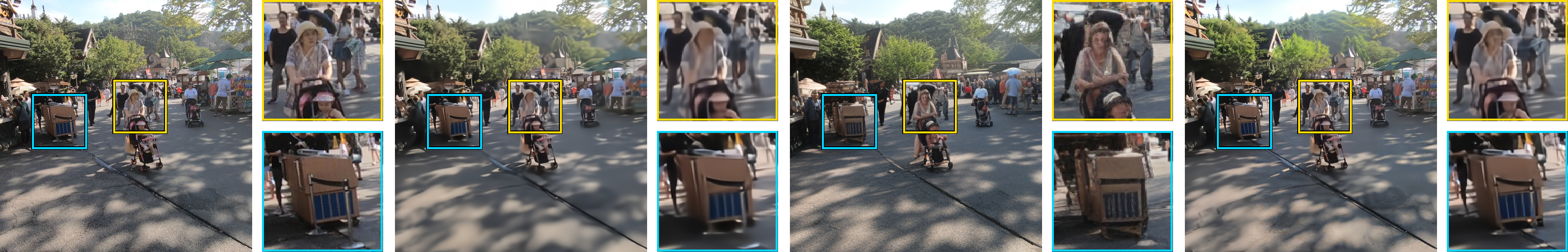}
\FigRow{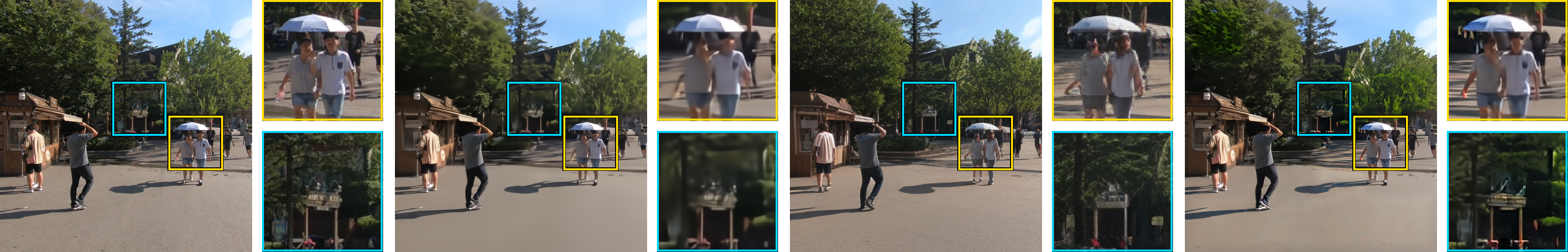}
\FigMethods
\caption[]{Additional visual comparisons on REDS (continued).}
\end{figure*}

\begin{figure*}[p]
\centering
\ContinuedFloat
\FigRow{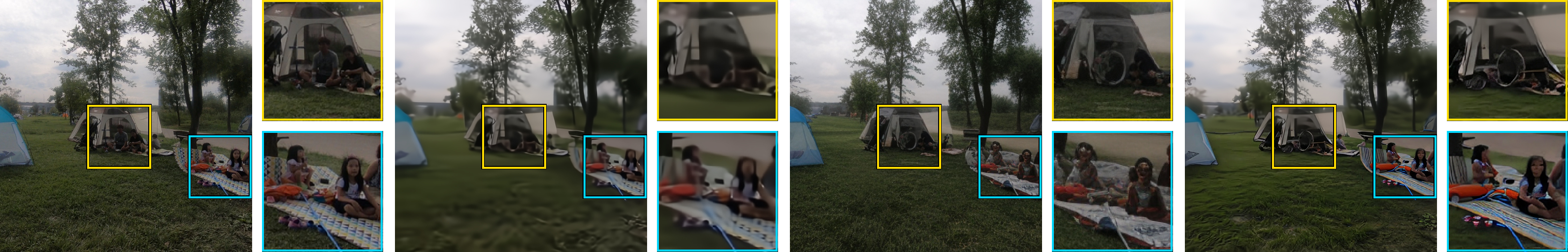}
\FigRow{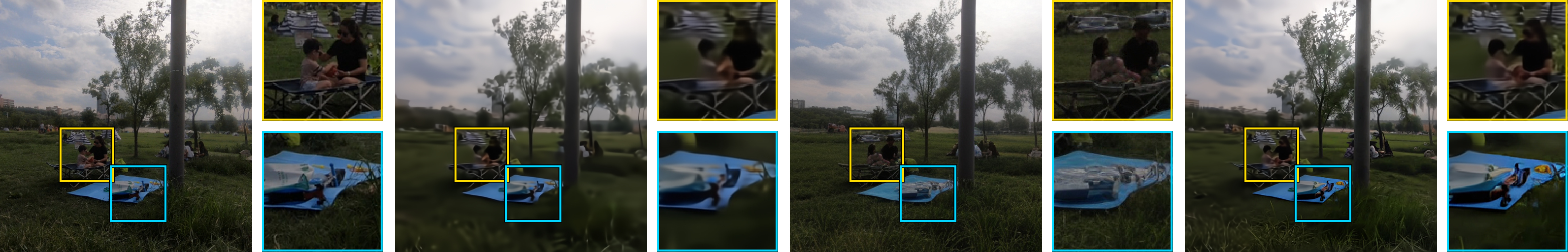}
\FigRow{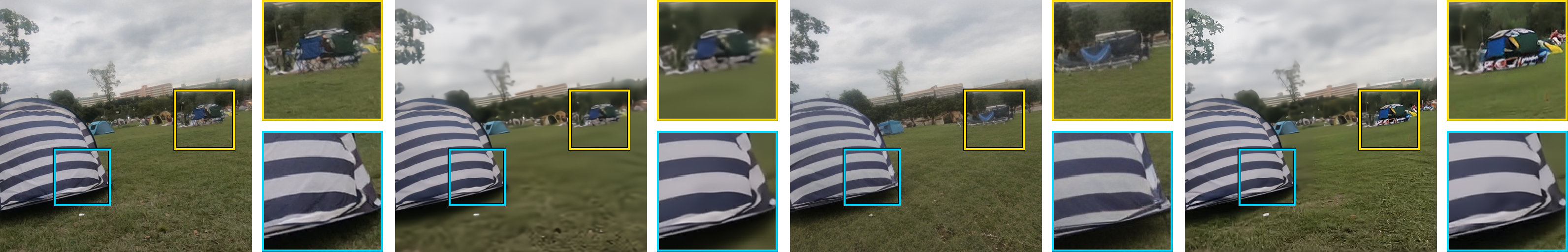}
\FigRow{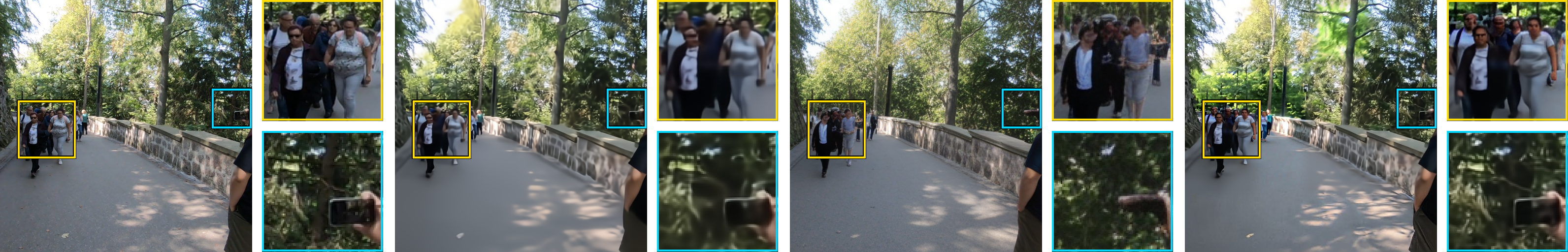}
\FigRow{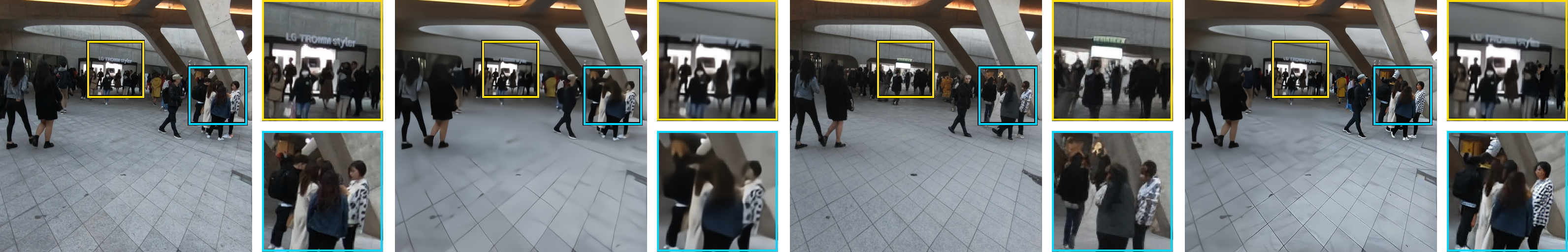}
\FigRow{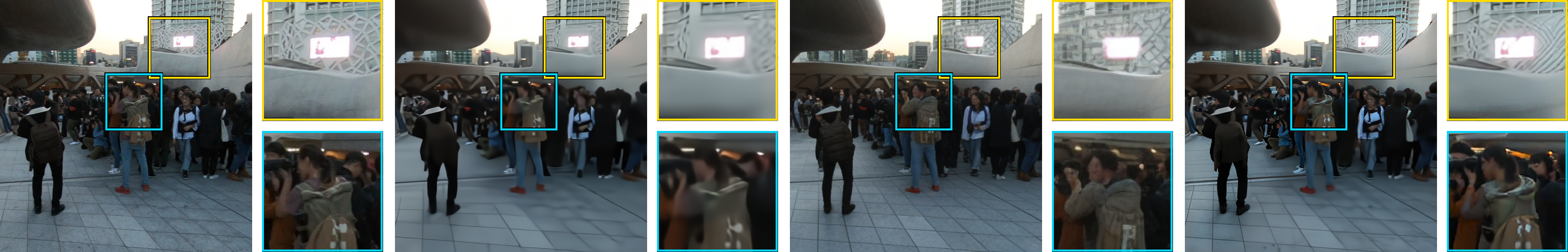}
\FigMethods
\caption[]{Additional visual comparisons on REDS (continued).}
\end{figure*}
\endgroup

\end{document}